\documentclass{article}
\usepackage{iclr2027_conference,times}

\usepackage{amsmath,amsfonts,bm}

\def\eqref#1{equation~\ref{#1}}

\def\1{\bm{1}}

\DeclareMathAlphabet{\mathsfit}{\encodingdefault}{\sfdefault}{m}{sl}
\SetMathAlphabet{\mathsfit}{bold}{\encodingdefault}{\sfdefault}{bx}{n}

\input{feature_style}
\definecolor{accent}{rgb}{0.251,0.427,0.494}
\newcommand{\rev}[1]{#1}
\newlength{\mygap}
\usepackage[hidelinks]{hyperref}
\usepackage{url}
\usepackage{booktabs}
\usepackage{graphicx}
\title{Executable annotations of SAE features}

\iclrfinalcopy
\author{Aditya N. Singh \\
Chicago Center for Theoretical Chemistry\\
University of Chicago\\
\texttt{ansingh@uchicago.edu}
}

\begin{document}

\maketitle

\begin{abstract}
  
Sparse autoencoder (SAE) features are used in practice through their descriptions. 
While features fire at a prevalence of $10^{-4}$, LLM descriptions are evaluated \rev{on balanced accuracy.}
Rescored at natural prevalence, descriptions collapse to 0.01--0.05 $F_1$ and describe concepts that are 40--200$\times$ more prevalent than the feature.

In this work, we show that annotating a feature is equivalent to learning a Boolean function over the one-hot encoding of a token and its context. 
We annotate every feature of three GemmaScope dictionaries by learning this function using a monotone linear threshold function (LTF) over (offset, token) literals, and evaluate it directly as a per-token detector on held-out text.
These annotations outscore LLM descriptions on the field's own benchmarks, and score $\sim$5--24$\times$ higher at natural prevalence.
Scored at this scale, the dictionary resolves into strata that balanced evaluation cannot distinguish, and the LTF weights expose multilingual concepts, boilerplate templates, and superposition directly.
Applied without modification to a protein language model, the same method recovers established structural motifs such as zinc-finger spacing, Kelch repeats, and P-loop motifs from sequence-only representations.
147k features across the three Gemma dictionaries are annotated and evaluated in 7 hours on one quad-GH200 node, with no LLM in the pipeline.
Code and annotations available at: \href{https://github.com/ansingh1214/feature-dissection}{\textcolor{accent}{github.com/ansingh1214/feature-dissection}}.
\end{abstract}

\section{Introduction}
How often does text mention the `Golden Gate Bridge'?
Qualitatively, we know that the phrase is rarer than the word `bridge', since not every bridge is the Golden Gate.
Quantitatively, a grep of the phrase answers the question. 
But what about the prevalence of the \textit{concept} of the Golden Gate Bridge?
Perhaps it includes the Presidio, and everything within five miles of the span; perhaps the fog, and the paint. 
``We drove across the bridge to Napa'' might carry the concept, but only for someone who lives west of the Bay.
To answer the question, every token within its context needs to be labeled yes or no.
The way this boundary is drawn is intrinsically subjective.

Sparse autoencoders (SAEs) decompose a large language model's (LLM) activations into features, each interpreted as a concept \citep{bricken2023monosemanticity, templeton2024scaling, gao2025scaling}.
If features do capture concepts, those concepts, unlike the ones judged by humans, have precise boundaries: LLMs and SAEs are deterministic, and whether a feature fires is determined entirely by the tokens in context.
In most applications, a feature is used through an LLM-written description, scored by an LLM judge on held-out text \citep{bills2023language, huang2023rigorously, paulo2025automatically, karvonen2025saebench}.
For the description to be accurate, the concept it names should be as rare as the feature, on the order of $10^{-4}$.

Here we directly consider determinism and the natural prevalence of a feature as guiding principles, and annotate it as a monotone linear threshold function (LTF) over a token and its context.
We evaluate descriptions and LTFs on held-out text at both standard and natural prevalence, and find that descriptions capture concepts much broader than the features they describe.
Annotating every feature of three GemmaScope dictionaries, we find that most \rev{annotations} are conjunctive.
The weights of the LTF are legible, and encode multilingual concepts, phrasal grammar, boilerplate templates, register, and superposition.
Applied to a protein language model with residue letters in place of tokens \citep{lin2023esm2, simon2025interplm}, the same fit yields 28 features that each carry the same annotation shifted by one residue and, when assembled, recover the known signature of a protein motif.

\section{What features compute}
\subsection{Features are Boolean functions}
A language model is a deterministic function of its input tokens, and so is the SAE attached to it.
Whether a feature fires on a given token is entirely determined by the tokens in context.
The input is a sequence of $L$ tokens from a vocabulary of size $V$, represented as a one-hot matrix $X \in \{0,1\}^{L \times V}$.
A SAE with dictionary size $D$ trained on the model's residual stream decomposes each token's representation into features.
Feature $i$ has activation $a_i(j) \geq 0$ at position $j$.
The contextualized one-hot representation at position $j$ is the window of $X$ centered at $j$ with half-width $R$, written $x^{(j)} \in \{0,1\}^{(2R+1) \times V}$, where $x^{(j)}_{r,v} = 1$ if the token at position $j+r$ is $v$.

\begin{figure}[t]
\centering
\includegraphics[width=\textwidth]{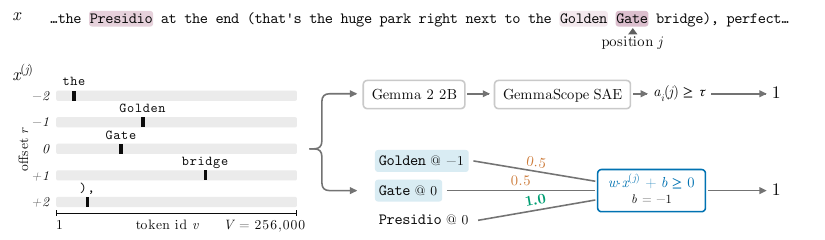}
\caption{A visualization of the annotation of an abstract concept.
The LTF takes the contextualized one-hot representation $x^{(j)}$ as input and classifies whether an SAE feature fires.
}
\label{fig:golden}
\end{figure}

Since the model and the SAE are deterministic, the activation $a_i(j)$ is fully determined by $x^{(j)}$.
\footnote{$R$ spans the full context in our experiments, so $x^{(j)}$ contains every token the models condition on. 
For the autoregressive model, $a_i(j)$ depends only on offsets $r \leq 0$; literals at $r > 0$ that receive weight are correlates of the firing.}
We threshold at a level $\tau$ to obtain a binary label $y_i(j) = \mathbf{1}[a_i(j) \geq \tau]$.
This is a Boolean function $f_i: \{0,1\}^{(2R+1) \times V} \to \{0,1\}$, and annotating a feature means describing $f_i$.

Consider a feature that detects mentions of the Golden Gate Bridge \citep{templeton2024scaling}.
It fires when `Golden' appears at offset $-1$ and `Gate' at offset $0$, or when `Presidio' appears at offset $0$.
Each entry $x^{(j)}_{r,v}$ is a literal, and the description is an OR of ANDs over those literals.
This structure is called a disjunctive normal form (DNF), and every Boolean function has one \citep{odonnell2014analysis}.

Finding the shortest DNF from examples is NP-hard \citep{pitt1988computational, feldman2009hardness}, and in our setting the number of literals $d = (2R+1)V$ is on the order of $10^8$.
However, the one-hot structure of $x^{(j)}$ constrains $f_i$.
At each offset exactly one token is present, so negations are redundant and $f_i$ is always a positive DNF.
We replace the search with a fit, approximating $f_i$ by a monotone linear threshold function \citep{muroga1971threshold},
\begin{equation}\label{eq:1}
\hat{y}_j = \mathbf{1}\!\left[\sum_{r,v} w_{r,v}\, x^{(j)}_{r,v} + b \geq 0\right], \qquad w \geq 0.
\end{equation}
The non-negativity constraint matches the monotone structure of $f_i$.
Under this model, $w(\texttt{Golden}, -1) = 0.5$, $w(\texttt{Gate}, 0) = 0.5$, $w(\texttt{Presidio}, 0) = 1.0$, and $b = -1.0$ recovers the Golden Gate feature.
The pair `Golden' then `Gate' scores $0$ and fires; `Presidio' alone also scores $0$ and fires; `Golden' alone scores $-0.5$ and does not.

Linear threshold functions over sparse literals are the standard model in ad-click prediction \citep{mcmahan2013ad}, text classification \citep{wang2012baselines}, and clinical risk scoring \citep{ustun2019learning}.
Algorithms for learning DNF pass through the same representation \citep{klivans2004learning}.
Monotonicity is inherited from the positive DNF structure.

\subsection{An annotation is a classifier}
In this work, we fit $(w, b)$ by minimizing class-weighted logistic loss with an $\ell_1$ penalty on the weights,
\begin{equation}\label{eq:2}
\mathcal{L}(w, b) = -\sum_j \left[ c_i\, y_i(j) \log \sigma(s_j) + (1 - y_i(j)) \log(1 - \sigma(s_j)) \right] + \lambda \sum_{r,v} w_{r,v},
\end{equation}
where $s_j = \sum_{r,v} w_{r,v}\, x^{(j)}_{r,v} + b$.
\rev{Here, $\mathcal{P}_i$ and $\mathcal{N}_i$ are the sets of positive and negative samples in the training set, respectively.}
\rev{$c_i = |\mathcal{N}_i| / |\mathcal{P}_i|$ is the class reweighting factor, where $|\cdot|$ denotes the size of a set.}
Under $w \geq 0$ the $\ell_1$ penalty reduces to a linear term, making the full objective smooth and convex (Appendix~\ref{app:convexity}).

\rev{We minimize Equation~\ref{eq:2} across a range of $\lambda$ values, and score each solution by $F_1$ on a held-out tune split at natural prevalence.}
Class weighting enters a well-specified logistic model only through the intercept (Appendix~\ref{app:prop1}), so the fitted $w$ is independent of the feature's rarity.
The decision threshold is chosen separately: $F_1(\theta)$ is piecewise constant, and a single sort of the tune scores finds the exact optimum (Appendix~\ref{app:sweep}).

The output is the triple $(w, b, \theta)$.
Under the $\ell_1$ penalty $w$ is sparse, and the annotation reads as a ranked list of (offset, token, weight) entries.
This setup is similar in spirit to Neuron to Graph \citep{foote2023neuron}, which builds a token-pattern graph for each neuron and scores it by predicting its activations, and to compositional explanations of neurons \citep{mu2020compositional}.

\begin{table}[t]
\caption{Judge scores for the LLM description and the classifier, 1000 features per SAE.
Detection is scored on balanced accuracy and SAEBench on accuracy, over the features both methods scored.
Standard errors are below 0.005.
$^\dagger$As published by \citet{karvonen2025saebench}, on their own random sample of 1000 features with their judge.}
\label{tab:eval}
\begin{center}
\begin{tabular}{lcccccc}
\toprule
 & \multicolumn{3}{c}{Detection} & \multicolumn{3}{c}{SAEBench} \\
\cmidrule(lr){2-4} \cmidrule(lr){5-7}
SAE & Haiku 4.5 & Opus 5 & Classifier & Published$^\dagger$ & Haiku 4.5 & Classifier \\
 & {\small \$66.72} & {\small \$459.48} & {\small ---} & {\small ---} & {\small \$2.69} & {\small ---} \\
\midrule
L19, 65k ($L_0{=}63$) & 0.831 & 0.851 & \textbf{0.902} & 0.870 & 0.886 & \textbf{0.922} \\
L19, 16k ($L_0{=}73$) & 0.849 & 0.875 & \textbf{0.893} & 0.846 & 0.854 & \textbf{0.892} \\
L12, 65k ($L_0{=}72$) & 0.820 & 0.841 & \textbf{0.880} & 0.842 & 0.862 & \textbf{0.900} \\
\bottomrule
\end{tabular}
\end{center}
\end{table}

\subsection{Fitting at scale}
The objective is convex, but it has ${\sim}10^8$ variables.
The optimality conditions at $w = 0$ yield a closed-form enrichment test per literal (Appendix~\ref{app:kkt}).
A literal survives only if it is enriched among positives, with $\lambda$ setting the bar.
We screen further with a Bonferroni-corrected Poisson test (Appendix~\ref{app:screen}).
For a typical feature, screening cuts the number of literals from ${\sim}10^8$ to ${\sim}10^3$.

We solve on the surviving literals with L-BFGS-B over a geometric grid of 75 $\lambda$ values, warm-starting each fit from the previous solution (Appendix~\ref{app:path}).
Each solve runs on a strong-rule candidate set \citep{tibshirani2012strong}, and we verify the optimality conditions across all survivors, adding any violator and re-solving until none remain.

\section{Evaluating annotations}\label{sec:eval}
\subsection{At evaluation prevalence}
We use two published protocols: detection \citep{paulo2025automatically} and the SAEBench autointerp score \citep{karvonen2025saebench}.
In both, an explainer LLM reads excerpts where the feature fires and writes a description; an LLM judge then labels fresh excerpts against it.
Detection is scored on balanced accuracy over excerpts drawn 1:1 from activating and non-activating documents; SAEBench on accuracy over excerpts drawn 4:10.
Excerpt counts and the full construction are pinned in Appendix~\ref{app:protocols}.

We take three SAEs from GemmaScope \citep{lieberum2024gemmascope}, trained on the residual stream of Gemma 2 2B: dictionary sizes 16k and 65k at layer 19, and 65k at layer 12.
From each, we draw 1000 features randomly from those that fire at least 200 times in held-out text, matching the sample size of SAEBench.
We label a token positive if the feature fires at all, and fit as in Section~2 (Appendix~\ref{app:data}).
Unless stated otherwise, descriptions and judgments come from Claude Haiku 4.5.

\rev{While the classifier's threshold is chosen on tokens at natural prevalence, the evaluations score excerpts drawn 1:1 in detection and 4:10 in SAEBench.}
The window and the ratio skew the class imbalance: an excerpt activates if any of its tokens does, and the drawn ratios are far above natural prevalence.
To account for this imbalance, we tune the decision threshold on the tune split at the evaluation's ratio, leaving $(w, b)$ fixed (Appendix~\ref{app:prop1}).
The tuned classifier is then scored on the same held-out excerpts the judge labels.

The average accuracy scores are reported in Table~\ref{tab:eval}.
The classifier scores higher than the description on both detection and SAEBench.
On detection, it is higher for 69--83\% of the features across the three SAEs.
On SAEBench, it is higher or equal for 79--80\%.
We also report the published SAEBench scores on their own set of 1000 features.
Compared to their evaluation, our judge scores ${\sim}0.01$--$0.02$ higher.
With Claude Opus 5 writing and judging the descriptions \rev{(Appendix~\ref{app:saebench})}, the scores rise by \rev{0.02--0.04} and remain below the classifier on all three SAEs.

\subsection{At natural prevalence}\label{sec:natural}
\begin{figure}[t]
\centering
\includegraphics[width=\textwidth]{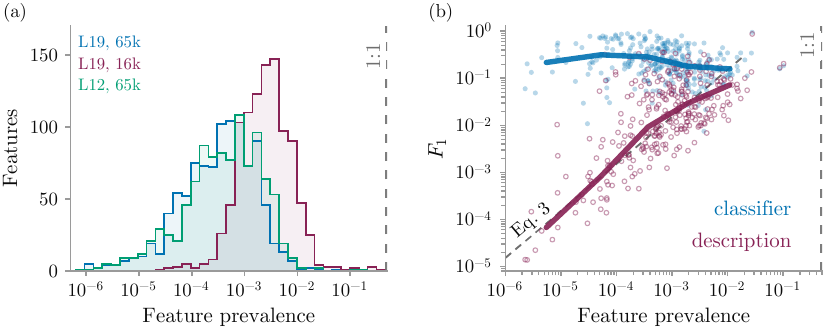}
\caption{Prevalence and scores at natural prevalence.
(a) The distribution of feature prevalence $\pi_i$ for the 1000 features per SAE on held-out text. The dashed line marks the 1:1 evaluation ratio.
(b) Per-feature $F_1$ vs prevalence, for the 300 features in Section~\ref{sec:natural}.
The solid lines are binned medians, and the dashed guide is Equation~\ref{eq:f1prev} at the descriptions' median $\mathrm{TPR}$ and $\mathrm{FPR}$.
}
\label{fig:ruler}
\label{fig:scatter}
\end{figure}
\begin{table}[t]
\caption{Median token-level scores at natural prevalence, 100 features per SAE.
The description's rates are measured on the judged sample, and its $F_1$ is computed from those rates and the exact counts of firing and non-firing tokens and the classifier is scored on the held-out test split (Appendix~\ref{app:tokeneval}).
}
\label{tab:token}
\begin{center}
\begin{tabular}{lccccccc}
\toprule
 & & \multicolumn{3}{c}{LLM Description\,{\small(\$91.08)}} & \multicolumn{3}{c}{Classifier} \\
\cmidrule(lr){3-5} \cmidrule(lr){6-8}
SAE & median $\pi_i$ & $\mathrm{TPR}$ & $\mathrm{FPR}$ & $F_1$ & $\mathrm{TPR}$ & $\mathrm{FPR}$ & $F_1$ \\
\midrule
L19, 65k ($L_0{=}63$) & $4.2\times10^{-4}$ & 0.80 & $7.4\times10^{-2}$ & 0.0098 & 0.26 & $3.2\times10^{-4}$ & \textbf{0.24} \\
L19, 16k ($L_0{=}73$) & $2.5\times10^{-3}$ & 0.53 & $9.5\times10^{-2}$ & 0.046 & 0.25 & $1.6\times10^{-3}$ & \textbf{0.21} \\
L12, 65k ($L_0{=}72$) & $4.5\times10^{-4}$ & 0.66 & $9.3\times10^{-2}$ & 0.012 & 0.21 & $4.1\times10^{-4}$ & \textbf{0.19} \\
\bottomrule
\end{tabular}
\end{center}
\end{table}

Both protocols evaluate at a fixed ratio, 1:1 in detection and 4:10 in SAEBench, to judge the description.
As shown in Figure~\ref{fig:ruler}, the actual firing rate is two to three orders of magnitude rarer than the evaluation ratios.
The description corresponds to a concept, and for the description to be accurate, the concept's prevalence should match the feature's.

Consider again the Golden Gate feature of Section~2 and two descriptions of it: ``mentions of the Golden Gate Bridge'' and ``mentions a bridge''.
At 1:1, random excerpts contain almost no bridges, so the judge never has to tell the two apart, and the two score nearly the same.
At natural prevalence, most mentions of a bridge are not the Golden Gate.

To quantify this, we define $\pi_i = |\mathcal{P}_i|\,/\,(|\mathcal{P}_i| + |\mathcal{N}_i|)$ as the prevalence of feature~$i$.
At a prevalence of a few in ten thousand, accuracy no longer separates descriptions: labeling every token negative scores $1 - \pi_i$.

Under class imbalance, it is standard to consider $F_1$ \citep{davis2006relationship} instead.
\rev{When $\mathrm{FPR} \gg \pi_i$}, $F_1$ takes the form (Appendix~\ref{app:f1derivation}):
\begin{equation}\label{eq:f1prev}
  F_1 \;\approx\;\frac{2\;\mathrm{TPR}}{\mathrm{FPR}}\;\pi_i\;,
\end{equation}
where $\mathrm{TPR}$ is the true-positive rate (fraction of firing tokens the description covers) and $\mathrm{FPR}$ is the false-positive rate (fraction of non-firing tokens
it covers).
In Equation~\ref{eq:f1prev}, $\mathrm{TPR}$ and $\mathrm{FPR}$ are conditioned on the class, so neither depends on $\pi_i$.
The false-positive rate of ``mentions a bridge'' is set by how often text mentions bridges; it does not shrink with the feature's prevalence.\footnote{This assumes no covariate shift, i.e. the distribution of non-firing tokens is the same at evaluation and natural prevalence. Both are drawn from the same held-out corpus in our experiments.}
As $\pi_i$ falls, $F_1$ falls with it.

To measure the $F_1$ at natural prevalence, we take the descriptions of the features from Section~3.1, and measure the true-positive and false-positive rates.
Similar to fuzzing \citep{paulo2025automatically}, the LLM judge reads an excerpt with one token at the center marked and answers whether the feature fires on the marked token (Appendix~\ref{app:tokeneval}).
Out of the 1000 features per SAE in the previous section, 100 are drawn at random.
For each feature 50 firing tokens and 2000 non-firing tokens are selected from held-out text, with additional samples being drawn for twelve of the features to get an accurate estimate (Appendix~\ref{app:tokeneval}).
\rev{The classifier, with its threshold chosen at natural prevalence, is also evaluated on the same held-out text.}

The median $\mathrm{TPR}$ and $\mathrm{FPR}$, along with the $F_1$ score over the 100 features, are reported in Table~\ref{tab:token}.
The LLM descriptions score a median $F_1$ of 0.01 for the two 65k SAEs and 0.05 for the 16k SAE.
The classifier scores $\sim$16-24 times higher for the two 65k SAEs and $\sim$5 times for the 16k SAE.
The $\mathrm{FPR}$ illustrates the mismatch between the feature firing rate and the prevalence of a concept described by an LLM.
The concepts the descriptions pick out cover ${\sim}40$--$200$ times more text than the features fire on.
Figure~\ref{fig:scatter} shows the per-feature $F_1$ against the firing fraction.
The description's $F_1$ rises with the prevalence, tracking Equation~\ref{eq:f1prev} at the median rates.

\rev{The same comparisons with an LLM judge that has a tuned threshold, with descriptions written from more examples, and with lower literal counts, are shown in Appendices~\ref{app:tuned}, \ref{app:moreex} and~\ref{app:short}, respectively.}
\rev{Finally, the excerpt-level comparison is reported in Appendix~\ref{app:excerpt}.}

\section{A census of GemmaScope}\label{sec:census}
We now fit a classifier for every feature of the three SAEs.
The label threshold $\tau$ is set at $0.15$ of each feature's scaled activation, and firing tokens below it are dropped from the population, so weak firings count neither as positives nor negatives.
The fits are scored on samples of the 250-million-token test split, and the full results are reported in Appendix~\ref{app:census}.

Fitting takes ${\sim}7$ hours on a single quad-GH200 node and annotates 146,553 of the 147,456 features.
Consistent with our results on the 300 features from Table~\ref{tab:token}, the median $F_1$ is 0.23--0.29 across the SAEs, ${\sim}$460--1,600 times higher than the baseline $2\pi_i$, the score of labeling every token positive.
More than 39,000 features score above an $F_1$ of 0.5, and more than 114,000 above 0.1.

\subsection{Most \rev{annotations} are conjunctive}

\begin{figure}[t]
\centering
\includegraphics[width=\textwidth]{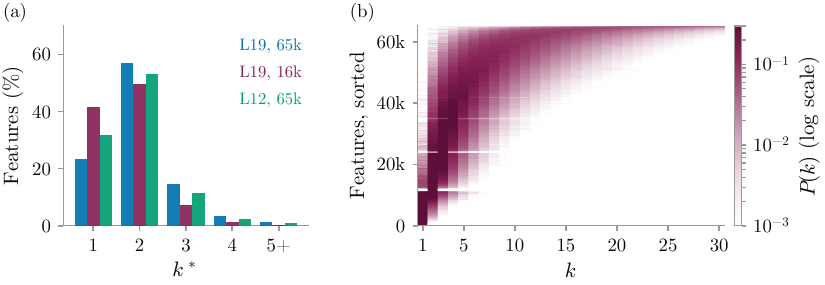}
\caption{
(a) The distribution of $k^*$, the minimum number of literals needed to cross the threshold, for each SAE.
This is a property of the classifier's weights alone.
(b) The smallest number of literals needed to cross the threshold at each true positive of the layer-19 65k SAE.
Each row is one feature, rows are averaged in blocks of 128 and sorted by mean $k$, with color showing $P(k)$ on a log scale.
White bands are features that always clear at a single $k$.
}
\label{fig:anatomy}
\end{figure}

\rev{We turn to characterizing what SAE features capture.}
Given the form of the classifier, we can read off whether \rev{it} fires on a single token or requires a phrase. 
Weights are non-negative, so each token can only add evidence toward the threshold. 
If one token clears it alone, nothing in the surrounding context can prevent the classifier from firing. 
We define $k^*$ as the smallest number of literals, taking at most one per offset, that together clear the threshold and compute it through a simple greedy pass over the weights.
The distribution of $k^*$ for all features across the three SAEs is shown in Figure~\ref{fig:anatomy}(a).
Across the three dictionaries, 58--77\% of \rev{annotations} are conjunctive, requiring more than one literal to fire, with the mode and median of $k^*$ both at 2.
We also find that for layer 19, widening the dictionary from 16k to 65k drops the single-literal share from 42\% to 23\% (Table~\ref{tab:census}).

The median classifier retains roughly $10^{-6}$ of the possible literals (Table~\ref{tab:census}).
This is suggestive of phrasal structure, i.e. the classifier selects a small vocabulary of tokens across offsets and requires at least two to co-occur.
To verify this, we consider the true positives of the layer-19 65k SAE on held-out text.
At each one, both the feature and the classifier fire, so literals in the window must sum above the threshold.
We compute the smallest number needed to get there.
Note that these sets of literals, or phrases, are sufficient in that the classifier fires whenever they occur, regardless of the surrounding context.
Figure~\ref{fig:anatomy}(b) shows each feature's distribution of $k$ over its true positives.
We find that most of these instances are short phrases of a few literals, with 75\% requiring $k \leq 3$.
The examples range from single tokens such as `sauce' at $k=1$, to phrases like `ice cream' at $k=2$ and `Thanks in advance' at $k=3$, all the way to a run of fives at $k=11$ (Appendix~\ref{app:phrases}).

This \rev{phrasal} structure sets the false-positive rate.
For the classifier to mislabel a token, the surrounding text must contain the phrase without the feature firing.
A single common token appears everywhere while two specific tokens at a fixed spacing are exceedingly rare (`Golden' is common but  `Golden' followed by `Gate' is not).
The low false-positive rates in Table~\ref{tab:token} are consistent with this observation: the phrases the classifier detects are genuinely rare.

\subsection{Case studies}
All examples here are from the layer-19 65k dictionary of GemmaScope.
We start by considering the simplest example, a feature that detects a token:
\begin{fellas}
\fline{60094}{1.000}{\lw{BackColor@0}{2.00}}
\end{fellas}

Here the feature and the $F_1$ are shown first, followed by the literals and their weights, with \tb{} marking a token boundary.
Any literal with weight at least one clears the threshold alone, and is colored green.

\vspace{\mygap}
\vspace{-1pt}
We find a range of disjunctions:

\begin{fellas}
\fline{23858}{0.998}{\lw{\tb that@0}{9.93}, \lw{\tb That@0}{5.40}, \lw{That@0}{4.73}, \lw{that@0}{2.00}}
\fline{4400}{0.989}{\lw{9@0}{1.94}, \lw{\tb nine@0}{1.01}, \lw{9@$-$1}{0.95}, \lw{\tb @$-$2}{0.04}}
\fline{7134}{0.968}{\lw{5@0}{1.93}, \lw{\tb five@0}{1.00}, \lw{5@$-$1}{1.00}}
\end{fellas}
where the feature detects the same word across casings, or the same number as a digit or a word.

Next we find conjunctions, simple phrases such as:
\begin{fellas}
\flinec{27607}{0.983}{\chip{\tb such\tb as}}{\lw{\tb as@0}{0.98}, \lw{\tb such@$-$1}{0.52}, \lw{such@$-$1}{0.11}, \lw{\tb such@$-$2}{0.04}}
\flinec{54579}{0.981}{\chip{\tb because\tb of}}{\lw{\tb of@0}{0.98}, \lw{\tb because@$-$1}{0.55}, \lw{\tb Because@$-$1}{0.24}, +1}
\flinec{807}{0.952}{\chip{\tb some\tb of}}{\lw{\tb of@0}{0.98}, \lw{\tb some@$-$1}{0.38}, \lw{\tb Some@$-$1}{0.04}}
\end{fellas}
Here no single literal clears the threshold, so we include the caught phrase in blue.
The phrase need not be contiguous:
\begin{fellas}
\flinec{62929}{1.000}{\chip{\tb System\gap Text}}{\lw{Text@$-$1}{0.67}, \lw{\tb System@$-$3}{0.67}}
\end{fellas}
Here $\cdots$ marks the token between \texttt{System} and \texttt{Text}. The feature fires on \texttt{System.Text}.
\vspace{\mygap}

Beyond phrases, we find examples of denotations:
\begin{fellas}
\fline{36902}{0.928}{\lw{delta@0}{1.20}, \lw{\tb delta@0}{1.17}, \lw{δ@0}{1.12}, \lw{\tb δ@0}{1.09}, +58}
\fline{45978}{0.886}{\lw{Delta@0}{1.23}, \lw{Δ@0}{1.11}, \lw{\tb Δ@0}{1.08}, \lw{\tb Delta@0}{0.99}, \lw{\tb delta@0}{0.98}, +37}
\fline{669}{0.936}{\lw{sigma@0}{13.67}, \lw{\tb Gaussian@0}{7.41}, \lw{\tb Sigma@0}{5.40}, \lw{\tb sigma@0}{4.94}, \lw{σ@0}{4.81}, +1}
\fline{4501}{0.921}{\lw{rho@0}{1.76}, \lw{\tb Rho@0}{1.52}, \lw{\tb rho@0}{1.48}, \lw{\tb Rhodes@0}{1.43}, \lw{ρ@0}{1.36}, \lw{\tb resistivity@0}{1.24}, +46}
\end{fellas}
\noindent where the $\sigma$ feature carries \texttt{Gaussian} and the $\rho$ feature carries \texttt{resistivity}.
$\rho$ also fires on \texttt{Rhodes}, which appears to be a collision.

\vspace{\mygap}
Some features are multilingual:
\begin{fellas}
\fline{2902}{0.971}{\lw{\tb Zhang@0}{1.36}, \lw{Zhang@0}{1.28}, \lw{zhang@0}{1.21}, \lw{\tb Jang@0}{1.05}, \lw{\zh{张}@0}{1.02}, +14}
\fline{14407}{0.894}{\lw{\zh{以}@0}{23.93}, \lw{\tb \ar{به}@0}{19.73}, \lw{\zh{向}@0}{12.65}, \lw{\ar{به}@0}{12.65}, \lw{\tb naar@0}{2.00}}
\end{fellas}
\zh{张} is the word Zhang in Chinese, and \texttt{Jang} is its Korean form.
The feature f14407 is the concept `towards' (expressed in non-English).

\vspace{\mygap}
A lot of features capture boilerplate templates:
\begin{fellas}
\flinec{1722}{0.952}{\chip{\tb hereby\tb granted\gap \tb charge}}{\lw{\tb granted@$-$5}{0.47}, \lw{\tb hereby@$-$6}{0.47}, +1}
\flinec{34794}{0.918}{\chip{<bos>\gap \tb *\tb Copyright\tb (c)}}{\lw{\tb Copyright@$-$2}{0.26}, \lw{c@0}{0.25}, \lw{\tb *@$-$3}{0.23}, +4}
\flinec{10462}{0.951}{\chip{\tb applicable\tb law\gap \tb agreed\gap \tb writing\gap \tb software}}{+7}
\end{fellas}
\vspace{\mygap}

Similar to rho and Rhodes, some features carry two unrelated concepts, often understood as superposition \citep{elhage2022superposition}:
\begin{fellas}
\fline{13544}{0.798}{\lw{\tb Minnesota@0}{1.39}, \lw{\tb Norwegian@0}{1.32}, \lw{hydroxy@0}{1.30}, \lw{\tb Norway@0}{1.30}, \lw{\tb Mn@0}{1.28}, \lw{\tb hydroxy@0}{1.26}, \lw{\tb throm@0}{1.25}, \lw{\tb Alaska@0}{1.23}, \lw{\tb Minneapolis@0}{1.23}, \lw{\tb MN@0}{1.22}, \lw{\tb Vikings@0}{1.21}, \lw{Mn@0}{1.21}, \lw{\tb manganese@0}{1.20}, \lw{mn@0}{1.17}, +202}
\end{fellas}
Here the Minnesota associations (Vikings, Scandinavian heritage) collide with manganese and its biology, presumably through the shared abbreviation MN.

\vspace{\mygap}
There exist a couple of instances of learned stereotypes \citep{templeton2024scaling}, for example:
\begin{fellas}
\fline{34073}{0.680}{\lw{\tb spell@0}{1.29}, \lw{\tb wizard@0}{1.26}, \lw{\tb Wizard@0}{1.24}, \lw{\tb witch@0}{1.23}, \lw{\tb conj@0}{1.19}, \lw{\tb Mage@0}{1.19}, \lw{\tb Prophet@0}{1.18}, \lw{\tb Witch@0}{1.18}, {\color{inkmid}\dots}, \lw{\tb gypsy@0}{1.02}, +236}
\end{fellas}
This feature contains \texttt{\textvisiblespace gypsy} with weight 1.02.

\vspace{\mygap}
We end with our favorite feature:
\begin{fellas}
\fline{6692}{0.931}{\lw{\tb television@0}{1.66}, \lw{\tb laboratory@0}{1.59}, \lw{\tb telephone@0}{1.56}, \lw{\tb statistics@0}{1.52}, \lw{\tb automobile@0}{1.48}, \lw{\tb photographs@0}{1.48}, \lw{\tb Laboratory@0}{1.44}, \lw{\tb Television@0}{1.42}, \lw{\tb bicycle@0}{1.41}, \lw{\tb mathematics@0}{1.41}, \lw{\tb Mathematics@0}{1.40}, \lw{\tb adolescent@0}{1.40}, \lw{\tb Metropolitan@0}{1.39}, \lw{\tb laboratories@0}{1.39}, \lw{\tb photograph@0}{1.38}, \lw{\tb petroleum@0}{1.38}, \lw{Television@0}{1.35}, \lw{\tb metropolitan@0}{1.35}, \lw{\tb examinations@0}{1.34}, \lw{\tb tuberculosis@0}{1.33}, +102}
\end{fellas}

\subsection{\rev{Utilities}}\label{sec:using}
\rev{We provide three utilities that become easy with annotations of features through an LTF on one-hot contextualized tokens.}

\paragraph{\rev{Attribution.}}
\rev{Understanding how information about context is stored in the residual stream of a token requires descriptions of the top features activated at the token \citep{templeton2024scaling, marks2025auditing}, or an LLM trained to directly verbalize the residual stream \citep{frasertaliente2026nla}.}
\rev{Additionally, finding which specific tokens in context make a feature fire requires tracing the feature back to the input tokens through an attribution graph \citep{ameisen2025circuit, lindsey2025biology}.}
\rev{Since the LTF is a sum of non-negative weights, it is possible to understand why certain sets of features (those captured by the LTF) fire at a token, by computing marginals along the tokens in context.}
\rev{For each feature, this gives the weight of every token in context, i.e.\ how much it contributes towards the threshold.}
\rev{For instance, inspecting three features at \texttt{main} in \texttt{if \_\_name\_\_ == "\_\_main\_\_"}, we find one feature that is a token detector, another that detects the double underscores before \texttt{main}, and a third that captures the logical structure of the line (including \texttt{if} and \texttt{==}).}
\rev{Examples are shown in Appendix~\ref{app:attr}.}

\paragraph{\rev{Searching for concepts.}}
\rev{To find features corresponding to a concept (token / phrase), standard methods use LLMs, either by writing prompts \citep{templeton2024scaling, marks2025auditing} or by text-embedding similarity on descriptions \citep{lin2023neuronpedia}.}
\rev{Here, searching for features that correspond to single or multiple tokens or phrases just requires a grep over the annotations.}
\rev{For instance, grepping for `charge' gives three features, each corresponding to a different meaning of the word (payment, responsibility and allegation).}
\rev{Multiple examples are shown in Appendix~\ref{app:search}.}

\paragraph{\rev{Removing spurious correlations.}}
\rev{To set up a test for removing an unintended signal from linear probes of residual streams, \citet{marks2025sparse} train a probe on the mean-pooled layer-22 activations of Gemma 2 2B to predict professions (professor or nurse) based on biographies in which every professor is male and every nurse is female \citep{dearteaga2019bias}.}
\rev{The probe is then scored on a set where professions have no gender bias, both against the profession and against the gender of each biography, to understand how much of the signal of the probe comes from gender.}
\rev{They find that the probe relies on gender, with a balanced profession accuracy of 0.68 and a gender accuracy of 0.82.}
\rev{Finally, they show that removing 43 hand-curated features (SHIFT) changes these to 0.76 and 0.52.}

\rev{Searching for features with specific literals also gives a way to grep for broader concepts, which can be illustrated in the experiment above.}
\rev{We fit the same probe on the SAE features of each dictionary, averaged over the tokens of each biography.}
\rev{We take the list of gender indicators in \citet{dearteaga2019bias} (he, she, her, his, him, hers, himself, herself, mr, mrs, ms), and find all features where the corresponding tokens appear in the LTF weights above a threshold of 1.}
\rev{This gives us 94, 86 and 95 features for the layer-19 65k, layer-19 16k and layer-12 65k SAEs respectively, in the order of the 43 features chosen by hand in \citet{marks2025sparse}.}
\rev{Similar to SHIFT, we then zero out the weights of the screened gendered features, and consider the metrics.}
\rev{We find that after screening, the profession accuracy goes from 0.77--0.82 to 0.87--0.94, and the gender accuracy goes down from 0.68--0.73 to 0.52--0.55, indicating that the probe was using the gendered features as a shortcut.}
\rev{Performing feature attribution on the probe, we find that 4 of the 10 features contributing most to the decision boundary are screened features, in all three SAEs.}
\rev{We reran the same experiment by grepping for the same gender indicators in the Neuronpedia descriptions \citep{lin2023neuronpedia} of the layer-19 16k SAE, and found only 10 features.}
\rev{Removing these features did not change the scores, with the profession and gender accuracy changing by ${\sim}{\pm}0.01$.}
\rev{Details of this experiment are in Appendix~\ref{app:remove}.}

\section{Beyond text}

The construction of Section~2 requires the inputs to have a discrete vocabulary and a context window.
Here we annotate the features of InterPLM, an SAE dictionary trained on the protein language model ESM2-650M \citep{lin2023esm2, simon2025interplm}.
We take the SAE trained on the last layer (layer 33) and fit every feature on Swiss-Prot \citep{uniprot2025}.
The only modification is replacing the token vocabulary with residue letters and setting the window to span the full protein (Appendix~\ref{app:esm}).
The results of the fit are reported in Table~\ref{tab:esm}.

\begin{figure}[t]
\centering
\includegraphics[width=\textwidth]{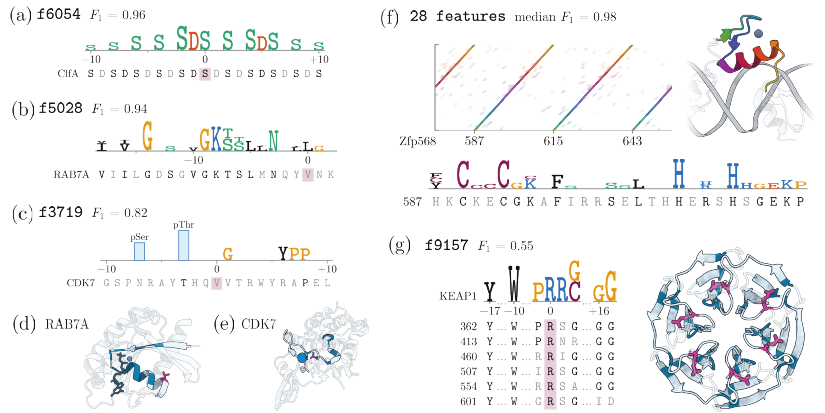}
\caption{Annotations of protein features from InterPLM (ESM2-650M, layer 33), fit on Swiss-Prot.
Residue height is proportional to weight and letters are colored by residue chemistry. Each feature is shown with its $F_1$ on the test split.
(a) A feature detecting the alternating serine--aspartate repeat, shown on the SD-repeat region of clumping factor A (ClfA).
(b) A feature reading the P-loop of RAB7A, with its weights reconstructing the motif G-x(4)-G-K-[ST].
(c) A feature with post-translational modifications (from the fit with Swiss-Prot annotations) as its strongest weights, aligned to the sequence of the CDK7 activation loop.
(d) The structure of RAB7A (PDB 1T91). The residue where the feature fires is highlighted in pink, and the residues matching the classifier's weights are shown in blue.
(e) The structure of CDK7 (PDB 8PYR). The residues are colored the same as in (d), and the phosphate on Thr170 is shown as a blue sphere.
(f) The activations of the 28 features along a stretch of Zfp568. The features are sorted, both in color and in row, by the order in which they fire in the zinc finger.
The structure on the right shows one of the fingers (residues 587--614) bound to DNA (PDB 5V3M).
The logo is shared by the 28 features and is given below.
(g) A feature activating on a conserved arginine in the Kelch domain of KEAP1.
Each row below the logo is aligned to the arginine where the feature fires.
The numbers on the left mark the position of the arginine.
The structure on the right (PDB 1ZGK) shows that these arginines occupy the same position in each of the six blades of KEAP1.
The arginine in the last blade is a false negative.
For all the features besides (c), $\tau = 0.5$.
All proteins shown here are from the test split.
}
\label{fig:esm}
\end{figure}
Similar to our results in Section~\ref{sec:census}, the annotations span a range of complexity.
Many features detect low-complexity regions such as runs of glutamine, asparagine, and lysine.
Figure~\ref{fig:esm}(a) shows a feature that detects an alternating serine--aspartate repeat, alongside the disordered region of a protein sequence it fires on.
Beyond these, we find multiple features that fire in proximity to established structural motifs, including ankyrin repeats, leucine-rich repeats, \rev{PPR, WD} and transmembrane helices \rev{(Appendix~\ref{app:motifs})}.
Figure~\ref{fig:esm}(b) shows a feature that reads the P-loop, with its weights reconstructing the motif G-x(4)-G-K-[ST].
The P-loop binds nucleotides through a coordinated Mg$^{2+}$ ion.
Figure~\ref{fig:esm}(d) shows the lysine and threonine residues of RAB7A, a small GTPase, coordinating a bound nucleotide and an Mg$^{2+}$ ion.
The feature fires seven residues downstream of the motif and its weights at the firing position include hydrophobic residues, presumably sensing the fold surrounding the site.

Swiss-Prot provides human-curated annotations of protein regions, including domains, binding sites, and post-translational modifications.
In the second run, we expand the vocabulary to include these annotations on top of residues.
The rest of the setup is exactly the same, and the results from the run are shown in Table~\ref{tab:esm}.
Two results are notable from this run: the $F_1$ almost doubles compared to the residue-only run, and the number of \rev{annotations} requiring only a single literal to fire increases by ${\sim}4\times$.
Among features with $F_1$ above 0.5, 60\% have a Swiss-Prot annotation as the highest weight.
Figure~\ref{fig:esm}(c) shows an example where the highest weight is a phosphorylated threonine, a post-translational modification that regulates the activity of many proteins, including kinases such as CDK7 (Figure~\ref{fig:esm}(e)).
Note that ESM2-650M does not explicitly include post-translational modifications.
The feature is presumably detecting correlations in sequence that capture where the modification occurs.

Some features fire periodically, once in every repeat of a motif.
Figure~\ref{fig:esm}(f) shows 28 such features in the zinc fingers of Zfp568, one firing at each position of the 28-residue repeat.
Zinc fingers are small DNA-binding units, often repeated back to back.
They use two cysteines and two histidines to coordinate with a zinc ion, and follow the established motif C-x(2)-C-x(12)-H-x(3)-H.
A single finger recognizes about three letters of DNA, so a protein with many fingers can recognize long DNA sequences.
Considering the weights of all 28 features together, we find that they reconstruct the exact motif, with each feature seeing it at a different offset.

As a final example, we consider a single feature that periodically fires across the Kelch domain of KEAP1, a ring of six repeated blades that binds NRF2, the main switch of the cell's defense against oxidative stress.
The feature peaks once in each blade, always at a conserved arginine (Figure~\ref{fig:esm}(g)).
In five of the six blades of KEAP1, the arginine directly contacts the glycine 16 residues downstream.
The classifier's top weights include this same pair of glycines.
\rev{Comparisons to LLM descriptions are in Appendix~\ref{app:esmdesc}.}

\section{Limitations and discussion}

\rev{Annotating a feature means learning a Boolean function from examples.}
\rev{Doing so with high fidelity requires the examples to have the correct balance between positives and negatives, which for SAE features (that are already rare under sparsity penalty) means either having access to examples with $10^4$ negatives per positive, or correcting for the imbalance after the fit by tuning.}
\rev{LLM descriptions are hard to tune (descriptions cannot become more specific by tuning), and for tractability are evaluated on balanced accuracy.}
\rev{Symptoms of this problem have been noted by \citet{templeton2024scaling} (features may represent something more specific than their descriptions capture) and \citet{paulo2025automatically} (a random draw of negatives might not contain the hard cases that would reveal a feature's specificity).}

\rev{A monotone LTF is a simple method that goes beyond token enrichment, can be run at scale, and can be tuned to give a more specific annotation that accounts for the class imbalance.}
The annotations are not exact, and limited by the expressivity of the model class.
The feature is a Boolean function of its window, so the gap is closable in principle, and richer executable classes\rev{, such as decision lists and $k$-DNF \citep{valiant1984theory, rivest1987learning} or thresholds over conjunctions of literals \citep{klivans2004learning},} inherit the same evaluation.

Circuit analysis explains a feature in terms of the features that feed into it \citep{marks2025sparse, ameisen2025circuit, lindsey2025biology}.
The annotation method here offers a complementary view, explaining the same feature in terms of its input.
It should be possible to combine the two and follow how phrases are assembled over the course of a forward pass.

The protein features of Section~5 recover functional sites, such as the P-loop and the zinc finger, across diverse protein families.
ESM2-650M is not trained on curated annotations or structure, so there must be an optimization pressure that leads it to encode the patterns.
Features without a curated annotation may reflect sequence-based correlations that have not yet been characterized \citep{styles2026learning}.

\subsubsection*{Acknowledgments}
The author would like to thank Aaron R. Dinner and Suriyanarayanan Vaikuntanathan for helpful discussions regarding this work.
The author is supported by the CCTCh fellowship from the Chicago Center for Theoretical Chemistry.
The author would also like to thank Anthropic for API credits through the AI for Science program and the NSF ACCESS program for compute through allocation CIS261309.

\newpage
\subsection*{Reproducibility statement}

The code for reproducing Sections~2, 4 and~5 along with all the annotations is available at \href{https://github.com/ansingh1214/feature-dissection}{\textcolor{accent}{github.com/ansingh1214/feature-dissection}}.
All corpora, models, and dictionaries are public.

\subsection*{AI use statement}

Claude Haiku 4.5 and Claude Opus 5 wrote descriptions and judged them for the evaluations in Section~\ref{sec:eval}.
Beyond these experiments, we used generative AI (Claude code) for assistance with coding and generating figures, searching for summaries of related work and polishing the draft.
We have reviewed all AI-assisted work and take responsibility for the final content of this work.

\bibliography{FeatureDissection}
\bibliographystyle{iclr2027_conference}

\appendix

\appendix
\makeatletter
\providecommand\FloatBarrier{\par\begingroup\let\@elt\relax
  \edef\@tempa{\@botlist\@deferlist}\ifx\@tempa\@empty\else\aftergroup\newpage\fi\endgroup}
\makeatother

\raggedbottom
\section{Fitting details}
\setcounter{subsection}{-1}

\subsection{Data, splits, and labels}\label{app:data}
All experiments run on a 500-million-token sample of the uncopyrighted subset of the Pile \citep{gao2020pile}, using the Gemma 2 2B tokenizer.
The SAE activations are stored at 64, 128, and 183 slots per token for the layer-19 65k, layer-19 16k, and layer-12 65k SAEs respectively.
The corpus is split into contiguous blocks: 25\% train, 25\% tune, and 50\% test.
The fits run on the train split, the decision threshold is chosen on the tune split, and the reported scores are measured on the test split.
Each feature is fit on a sample of these splits: 4{,}000 training positives with 40 negatives per positive, capped at 200{,}000 negatives.
The tune and test sets hold 2{,}000 and 4{,}000 positives, each with 40 negatives per positive and at least 500{,}000 and 1{,}000{,}000 negatives respectively.

A token's label comes from the feature's activation, and Sections~3 and~4 label differently.
In Section~3 the threshold is zero: a token is positive if the feature fires at all, i.e.\ its activation is strictly above zero.
In Section~4 the threshold sits 0.15 of the way between the feature's smallest and largest firing activation, a token is positive at or above it, and firing tokens below it are dropped from the population, counting neither as positives nor negatives.
Here the maximum is the largest activation over the corpus, and the minimum is given by the JumpReLU threshold.
\rev{For the 300 features from Table~\ref{tab:token}, moving the label threshold from zero to 0.15 raises the median $F_1$ from 0.24, 0.21, and 0.19 to 0.32, 0.29, and 0.22 for the layer-19 65k, layer-19 16k, and layer-12 65k SAEs respectively.}
\begin{center}
\begin{tabular}{lccc}
\toprule
 & Features & Label threshold & Population \\
\midrule
Section~3 & 1{,}000 per SAE & $> 0$ (fires at all) & every token \\
Section~4 & all 147{,}456 & $\geq$ 0.15 of the range & weak firings dropped \\
\bottomrule
\end{tabular}
\end{center}

\subsection{Convexity of the loss function}\label{app:convexity}
The loss function in Equation~\ref{eq:2} is minimized subject to $w \geq 0$. 
The intercept $b$ is not constrained or penalized.
Because of the positivity of $w$, the $\ell_1$ norm of the weights is the linear function $\sum_{r,v} w_{r,v}$.
Each term in the loss accumulated over the whole dataset is a convex function of $s_j$, and $s_j$ is affine in $(w, b)$.
Convexity is preserved under affine composition and nonnegative sums, so the loss function is a smooth convex function of $(w, b)$, i.e.\ every local minimum is global.
Both smoothness and convexity allow us to use a quasi-Newton method with box bounds (L-BFGS-B).

\subsection{Class weight, intercept, and the threshold}\label{app:prop1}
We start with a classic result: in a well-specified logistic model, multiplying the positive class weight by $c = |\mathcal{N}|/|\mathcal{P}|$ shifts the intercept by $\log c$ and leaves $w$ unchanged \citep{king2001logistic, elkan2001foundations}.
Well-specified means there exist $(w^*, b^*)$ such that $\sigma(w^* \!\cdot x + b^*) = P(y{=}1 \mid x)$ for every input $x$, or in other words the true conditional probability itself has the form given by the logistic model.
The result now follows by defining $p(x) = \sigma(w^* \!\cdot x + b^*)$, and considering the weighted loss of a score $s(x)$ (the cost of assigning score $s$ to an input $x$ with positive probability $p(x)$) as:
\begin{equation}\label{eq:pointloss}
\ell(s(x)) \;=\; -\,c\, p(x) \log \sigma(s(x)) \;-\; (1 - p(x)) \log\!\big(1 - \sigma(s(x))\big).
\end{equation}
Taking $\partial \ell / \partial s = 0$ gives
\begin{equation}\label{eq:oddsshift}
\frac{\sigma(s(x))}{1 - \sigma(s(x))} \;=\; c\, \frac{p(x)}{1-p(x)}
\quad\Longrightarrow\quad
s(x) \;=\; \log \frac{p(x)}{1-p(x)} \;+\; \log c .
\end{equation}
Matching the LHS and RHS and using the definition of $p(x)$, the score that minimizes the loss function is given by $s(x) = w^* \!\cdot x + (b^* + \log c)$. Hence, the $x$-dependence is captured by $w^*$, and the class imbalance only enters through the intercept.

The result above applies to a probabilistic label model, but here we are trying to functionally approximate a Boolean function, where $P(y{=}1|x)$ is either 0 or 1.
To reconcile this discrepancy, we first consider the case that the feature is indeed representable through a monotone LTF. 
Here, we can define a scaling term $\beta$ such that $\sigma(\beta(w^* \!\cdot x + b^*)) \to \mathbf{1}[w^* \!\cdot x + b^* \geq 0]$ as $\beta \to \infty$, recovering the deterministic label exactly in the limit.
In this case, the class imbalance is meaningless, i.e.\ the model achieves zero loss by simply placing all its weight on that literal, regardless of $c$.
However, since we use an $\ell_1$ penalty, the weights are finite, which implies that $\sigma(s)$ can take any value between 0 and 1. 
Hence, the fitted model is inherently probabilistic, and the result above applies.
\footnote{Since exactly one token is active per offset in our case, adding the same weight to every token at an offset could in principle absorb the class imbalance, but this costs $\lambda V$ more in penalty compared to $b$, which is unpenalized. The convexity of the loss function guarantees that the optimizer finds this cheaper solution.}

\label{app:sweep}%
In practice, given the finite number of samples, we choose $\theta$ directly rather than setting the threshold to $b + \log c$. To do so, we note that any form of class imbalance shifts all scores by the same constant, preserving their ordering. 
This lets us find the optimal threshold regardless of the positive-to-negative ratio the tune set is drawn at.
The threshold is chosen by maximizing $F_1$ on the tune set. Here we exploit the fact that $F_1(\theta)$ only changes when $\theta$ crosses a score in the tune set, so the optimum is attained at one of the distinct scores. 
The scores are sorted and $F_1$ is computed at every midpoint between consecutive values. 
The algorithm gives the exact maximizer of $F_1$ over the tune set at the cost of a single sort, $O(n \log n)$.

\subsection{Screening}\label{app:kkt}
At $w = 0$, the optimal intercept $b = 0$ (the class weight makes $\sigma(b) = 1/2$).
We define $n^{+}_{r,v}$ and $n^{-}_{r,v}$ as the number of positives and negatives that contain token $v$ at offset $r$ respectively.
The derivative of the loss in $w_{r,v}$ at $w = 0$ takes the form
\begin{equation}\label{eq:nullgrad}
\frac{\partial \mathcal{L}}{\partial w_{r,v}} \bigg|_{w = 0}
\;=\; \frac{1}{2}\left( n^{-}_{r,v} - c\, n^{+}_{r,v} \right) + \lambda .
\end{equation}
Hence for the derivative to be negative, the condition is given by:
\begin{equation}\label{eq:enrich}
\frac{1}{2}\left( c\, n^{+}_{r,v} - n^{-}_{r,v} \right) \;>\; \lambda .
\end{equation}
Hence, for a literal to have a negative gradient at $w = 0$, it should be enriched among the positives, i.e.\ appear at a higher rate there than among the negatives, with $\lambda$ setting the bar.

\label{app:screen}
A literal could be enriched by coincidence, so we additionally test each literal against a null model.
Specifically, we choose a Poisson null with Bonferroni correction: under the null, the label is independent of the literal, and the count of positives containing token $v$ at offset $r$ is Poisson with rate $n_r \cdot q_v$, where $q_v$ is the token's overall rate in the training split and $n_r$ is the number of positives with offset $r$ inside their document.
A literal is kept when the probability of a count at least as large as $n^{+}_{r,v}$ falls below $\alpha/d$ with $\alpha = 0.05$.
When no literal clears the bar, the 64 literals with the smallest p-values are kept instead.
For a typical feature, the screen cuts the number of literals from ${\sim}10^{8}$ to ${\sim}10^{3}$.

\subsection{The regularization path}\label{app:path}
After the screening step, the loss function is minimized over the surviving literals across a range of $\lambda$.
The optimization path starts at $\lambda_{\max}$, the smallest $\lambda$ at which no literal satisfies Equation~\ref{eq:enrich} and all weights are zero.
From there, 75 values of $\lambda$ descend geometrically to $10^{-5} \cdot \lambda_{\max}$, and each solve is warm-started from the previous solution.
Each solution along the path is scored by $F_1$ on the tune set.
If the best $F_1$ sits at the last value, the path is extended a decade at a time, at most three times.

The candidate literals for each solve are chosen by the strong rule \citep{tibshirani2012strong}.
A literal is a candidate if it already has a nonzero $w$, or if its gradient at the previous solution falls below the gap between the previous and current $\lambda$.
The objective over the candidates is solved with L-BFGS-B.
After the solve, the gradient is checked for every surviving literal outside the candidate set. 
Any literal with a negative gradient is added and the solve repeats, until no candidates remain.

\section{$F_1$ at low prevalence}\label{app:f1derivation}
In terms of raw counts, $F_1 = 2\,\mathrm{TP} / (2\,\mathrm{TP} + \mathrm{FP} + \mathrm{FN})$, where $\mathrm{TP}$, $\mathrm{FP}$, and $\mathrm{FN}$ are the true positives, false positives, and false negatives.
For feature $i$, the counts are $\mathrm{TP} = \mathrm{TPR} \cdot |\mathcal{P}_i|$, $\mathrm{FP} = \mathrm{FPR} \cdot |\mathcal{N}_i|$, and $\mathrm{FN} = (1 - \mathrm{TPR}) \cdot |\mathcal{P}_i|$.
Dividing through by $|\mathcal{P}_i| + |\mathcal{N}_i|$ gives the exact form
\begin{equation}\label{eq:f1exact}
F_1 \;=\; \frac{2\, \mathrm{TPR}\, \pi_i}{(1 + \mathrm{TPR})\, \pi_i + \mathrm{FPR}\, (1 - \pi_i)} .
\end{equation}
Since $\mathrm{TPR} \leq 1$, the first term in the denominator is at most $2\pi_i$. When $\mathrm{FPR} \gg \pi_i$, the denominator is dominated by $\mathrm{FPR}\,(1-\pi_i) \approx \mathrm{FPR}$, giving Equation~\ref{eq:f1prev}.

Labeling every token positive has $\mathrm{TPR} = \mathrm{FPR} = 1$, and the exact form gives $F_1 = 2\pi_i / (1 + \pi_i) \approx 2\pi_i$, the baseline of Section~4.
Labeling every token negative has $\mathrm{TP} = 0$, so $F_1 = 0$ while the accuracy is $1 - \pi_i$.
For the descriptions of Table~\ref{tab:token}, $\mathrm{FPR}$ is 40--200 times $\pi_i$, and Equation~\ref{eq:f1prev} applies.
For the classifier, $\mathrm{FPR}$ is at the scale of $\pi_i$ itself, and its $F_1$ comes from the counts directly.

\section{Evaluation constructions}

\subsection{Detection}\label{app:protocols}
The detection prompts, few-shot examples, and system message are taken verbatim from the EleutherAI \texttt{sae-auto-interp} repository at commit \texttt{65b2a33}, and the window selection is reimplemented against the pinned code.
Documents of the test split are tiled into 32-token windows, and a window's activation is the largest stored activation inside it.
The explanation is generated from 40 windows sampled by decile of activation rank.
The judged set holds 100 activating windows from an independently drawn seeded stream, and 100 windows from documents with no stored firing, shuffled once.
In the explainer prompts, runs of tokens strictly above 0.3 of the window maximum are wrapped in marks, as in \texttt{Greek relations with Egypt<< dates back to before >>2000 B.<<C>>}.
The judge scores five windows per API call.
A reply is parsed as the first bracketed list with one integer per window in the call; an unparsed batch scores $-1$ for each of its windows.
The replies fail to parse for 74 of 119{,}941 batches (0.06\%), and 370 of 599{,}701 labels fall outside $\{0,1\}$ (0.06\%).
The score is balanced accuracy over the 200 windows.

\subsection{SAEBench}\label{app:saebench}
We follow the SAEBench protocol exactly, pinned to commit \texttt{8042bb38}.
The window selection is reimplemented to match their setup.
Documents of the test split are tiled into 128-token sequences.
Windows are 21 tokens centered on activation peaks, spaced at least 10 tokens apart and at least 10 tokens from sequence boundaries.
The explainer sees 15 windows, 10 top and 5 importance-weighted (weights proportional to the squared activation). 
The judge sees 14, of which 2 top, 2 importance-weighted, and 10 random with activations zeroed.
A window is active when its peak is above 0.01 of the feature's maximum activation.
The explanation is capped at 30 tokens.
The judge replies with the comma-separated indices of the active windows, as in \texttt{1, 7, 8, 14}, capped at 64 tokens with one retry at 320.
For 60 of 2{,}999 features the reply remains unparseable after the retry, and they are excluded from the mean.
The score is accuracy over the 14.

\rev{For SAEBench, using Opus 5 to write and judge the explanations costs \$16.65, and gives us a score of 0.914, 0.889, and 0.892 for the layer-19 65k, layer-19 16k, and layer-12 65k SAEs respectively.
Descriptions for 10, 12, and 9 features of the layer-19 65k, layer-19 16k, and layer-12 65k SAEs respectively are refused by Opus 5 and are scored as zero.
These scores are higher than Haiku 4.5 but slightly below the classifier.}

\begin{center}
\begin{tabular}{lcc}
\toprule
 & Detection & SAEBench \\
\midrule
Window length (tokens) & 32 & 21 \\
Explainer windows & 40 & 15 \\
Judged windows & $100 : 100$ & $4 : 10$ \\
Marked above & $0.3 \times$ window max & --- \\
Active above & --- & $0.01 \times$ feature max \\
Windows per judge call & 5 & 14 \\
Explanation cap (tokens) & --- & 30 \\
Reply cap (tokens) & --- & 64, one retry at 320 \\
\bottomrule
\end{tabular}
\end{center}

\subsection{The marked-token evaluation}\label{app:tokeneval}
Similar to fuzzing \citep{paulo2025automatically}, the judge reads a 33-token excerpt, clipped at document boundaries, with the sampled token marked at the center.
Newlines render as $\hookleftarrow$.
The full prompt is shown in Figure~\ref{fig:promptB}.

\begin{figure}[!h]
\small
\begin{quote}
\promptfont
\textit{System:}\\[2pt]
You are an intelligent and meticulous linguistics researcher.\\[2pt]
You will be given a certain feature of text, such as ``male pronouns'' or ``text with negative sentiment''.\\[2pt]
You will then be given several text examples. Your task is to determine which examples possess the feature.\\[2pt]
For each example in turn, return 1 if the sentence is correctly labeled or 0 if the tokens are mislabeled. You must return your response in a valid Python list. Do not return anything else besides a Python list.\\[6pt]
\textit{User:}\\[2pt]
Feature explanation: \{explanation\}\\[2pt]
\textbf{Judge only the marked token: label 1 if the explanation applies to the token inside << >>, otherwise 0.}\\[2pt]
Text examples:\\[2pt]
Example 1:~ int USB\_RECIP\_INTERFACE = 0x01;$\hookleftarrow$~~~~~~~~private<< static>> final int USB\_RT\_ACM = UsbConstants.USB\_TYPE\_
\end{quote}
\caption{The judge prompt of the marked-token evaluation.
The sentence in bold is the only text added to the detection prompt; the few-shot examples and system message are unchanged, and the variant was frozen before the main run.
The rendered example is a firing token of feature 5119 of the layer-19 65k SAE.}
\label{fig:promptB}
\end{figure}

The prompt phrasing was chosen from three variants, piloted on five features of the layer-19 65k SAE. 
The selection criterion, fixed before the main run, was parse robustness first and lowest false-positive rate second.
Variant B won on both and was frozen for all subsequent experiments.

The description's $\mathrm{TPR}$ and $\mathrm{FPR}$ are measured on 50 firing and 2{,}000 non-firing tokens, then reweighted to natural prevalence to compute $F_1$.
When a description flags \rev{at most one} of its 2{,}000 negatives, the sample extends to 20{,}000 to resolve the false-positive rate. 
This happens for 12 of the 300 features.
Wilson 95\% intervals on $\mathrm{TPR}$ and $\mathrm{FPR}$ give bounds on $F_1$, since $F_1$ is monotone in both rates.
As a control, the same descriptions are judged on a balanced draw of 50 firing and 50 non-firing tokens, giving median balanced accuracies of 0.81, 0.70, and 0.75 for the three SAEs. 

The classifier is scored on exact counts over the whole test split.
To additionally validate the sampling, we also measure the classifier's $\mathrm{TPR}$ and $\mathrm{FPR}$ on the same sampled tokens and compute Wilson 95\% intervals. 
The resulting $F_1$ bounds cover the classifier's exact $F_1$, for 96--99 of 100 features per SAE.

\rev{We also perform two additional runs for the classifier, one where we only consider the literals at $r \leq 0$ (so the correlates are removed), and one where we restrict the LTF's window to $-16 \leq r \leq 16$. 
The results are shown in Table~\ref{tab:window}.
We find that restricting the window to $r \leq 0$ slightly decreases the $F_1$ compared to the full window case. 
For $-16 \leq r \leq 16$, we find that the $F_1$ slightly increases compared to the full window case.}

\begin{table}[!ht]
\color{black}\setlength{\tabcolsep}{5pt}
\caption{Median token-level scores at natural prevalence for the classifier with a restricted window, 100 features per SAE. 
The full window results are in Table~\ref{tab:token}.}
\label{tab:window}
\begin{center}
\begin{tabular}{lccccccccc}
\toprule
 & \multicolumn{3}{c}{Full window} & \multicolumn{3}{c}{$r \leq 0$} & \multicolumn{3}{c}{$-16 \leq r \leq 16$} \\
\cmidrule(lr){2-4} \cmidrule(lr){5-7} \cmidrule(lr){8-10}
SAE & $\mathrm{TPR}$ & $\mathrm{FPR}$ & $F_1$ & $\mathrm{TPR}$ & $\mathrm{FPR}$ & $F_1$ & $\mathrm{TPR}$ & $\mathrm{FPR}$ & $F_1$ \\
\midrule
L19, 65k & 0.26 & $3.2\times10^{-4}$ & 0.24 & 0.22 & $4.6\times10^{-4}$ & 0.21 & 0.29 & $3.1\times10^{-4}$ & 0.26 \\
L19, 16k & 0.25 & $1.6\times10^{-3}$ & 0.21 & 0.22 & $2.3\times10^{-3}$ & 0.18 & 0.25 & $1.6\times10^{-3}$ & 0.23 \\
L12, 65k & 0.21 & $4.1\times10^{-4}$ & 0.19 & 0.21 & $3.8\times10^{-4}$ & 0.19 & 0.26 & $3.6\times10^{-4}$ & 0.21 \\
\bottomrule
\end{tabular}
\end{center}
\end{table}

\subsection{\rev{Descriptions with a tuned threshold}}\label{app:tuned}
\rev{To tune the descriptions with a threshold, we repeat the same setup as in Appendix~\ref{app:tokeneval}, with the difference that the judge is asked to provide a score between 0 and 100 instead of a label (Figure~\ref{fig:promptScore}).}
\rev{For each feature, we first run the evaluation on a sample of 50 positives and 2,000 negatives (tune set) and ask the judge to provide a score for each example. 
Next, we find the threshold between 0 and 100 that maximizes the $F_1$ at natural prevalence within this tune set.
We then run the evaluation on a held-out sample of 50 positives and 2,000 negatives (test set) and compute the $F_1$ by applying the tuned threshold to the judge scores.}
\rev{When the threshold that maximizes the $F_1$ classifies at most one of the 2,000 negatives as positive, we increase the sample of negatives to 20,000.}
\rev{This happens for 49 of the 300 features.}

\begin{figure}[!h]
\small
\begin{quote}
\promptfont
\textit{System:}\\[2pt]
You are an intelligent and meticulous linguistics researcher.\\[2pt]
You will be given a certain feature of text, such as ``male pronouns'' or ``text with negative sentiment''.\\[2pt]
You will then be given several text examples. Your task is to determine which examples possess the feature.\\[2pt]
For each example in turn, return \textbf{a score from 0 to 100, where 100 means} the sentence is correctly labeled \textbf{and 0 means} the tokens are mislabeled. You must return your response in a valid Python list. Do not return anything else besides a Python list.\\[6pt]
\textit{User:}\\[2pt]
Feature explanation: \{explanation\}\\[2pt]
\textbf{Judge only the marked token: score from 0 to 100 how well the explanation applies to the token inside << >>.}\\[2pt]
Text examples:\\[2pt]
Example 1:~ int USB\_RECIP\_INTERFACE = 0x01;$\hookleftarrow$~~~~~~~~private<< static>> final int USB\_RT\_ACM = UsbConstants.USB\_TYPE\_
\end{quote}
\caption{\rev{The judge prompt of the tuned-threshold evaluation.
The differences from Figure~\ref{fig:promptB} are highlighted in bold.}}
\label{fig:promptScore}
\end{figure}

\begin{table}[!ht]
\color{black}
\caption{Median token-level scores at natural prevalence for descriptions with a tuned threshold, 100 features per SAE. 
The classifier columns are the same as in Table~\ref{tab:token}.}
\label{tab:tuned}
\begin{center}
\begin{tabular}{lccccccc}
\toprule
 & & \multicolumn{3}{c}{LLM Description\,{\small(\$227.25)}} & \multicolumn{3}{c}{Classifier} \\
\cmidrule(lr){3-5} \cmidrule(lr){6-8}
SAE & median $\pi_i$ & $\mathrm{TPR}$ & $\mathrm{FPR}$ & $F_1$ & $\mathrm{TPR}$ & $\mathrm{FPR}$ & $F_1$ \\
\midrule
L19, 65k ($L_0{=}63$) & $4.2\times10^{-4}$ & 0.18 & $5.5\times10^{-3}$ & 0.015 & 0.26 & $3.2\times10^{-4}$ & \textbf{0.24} \\
L19, 16k ($L_0{=}73$) & $2.5\times10^{-3}$ & 0.22 & $1.7\times10^{-2}$ & 0.067 & 0.25 & $1.6\times10^{-3}$ & \textbf{0.21} \\
L12, 65k ($L_0{=}72$) & $4.5\times10^{-4}$ & 0.16 & $5.3\times10^{-3}$ & 0.019 & 0.21 & $4.1\times10^{-4}$ & \textbf{0.19} \\
\bottomrule
\end{tabular}
\end{center}
\end{table}

\rev{The results are shown in Table~\ref{tab:tuned}.}
\rev{We find that tuning decreases the false positive rate by ${\sim}$6--18 times, but also decreases the true positive rate by 2--4 times.}
\rev{While the $F_1$ increases by ${\sim}1.5\times$ compared to the untuned case, it is still 3--16$\times$ lower than the classifier.}

\subsection{\rev{Descriptions from more examples}}\label{app:moreex}
\rev{The same experiment in Appendix~\ref{app:tokeneval} is run, but with a different setup for descriptions.}
\rev{Here, 500 activating and 500 non-activating examples are shown to the explainer, ${\sim}10$ times more than the autointerp pipelines above \citep{paulo2025automatically, karvonen2025saebench}.}
\rev{The only modification to the explainer prompt is the line ``You will also be given text examples on which the feature is not active. Your explanation should not apply to them.''}
\rev{The evaluations are the same as before.}
\rev{The results are in Table~\ref{tab:moreex}, and we observe that while providing more examples of positives and negatives boosts the $F_1$ by 1.3--1.9 times, the score is still ${\sim}3$--$13$ times lower than the classifier.}

\begin{table}[!ht]
\color{black}
\caption{Median token-level scores at natural prevalence for descriptions written from 500 activating and 500 non-firing windows, 100 features per SAE.
The last column is the description $F_1$ in Table~\ref{tab:token}.}
\label{tab:moreex}
\begin{center}
\begin{tabular}{lccccc}
\toprule
 & & \multicolumn{3}{c}{LLM Description\,{\small(\$104.63)}} & Table~\ref{tab:token} \\
\cmidrule(lr){3-5} \cmidrule(lr){6-6}
SAE & median $\pi_i$ & $\mathrm{TPR}$ & $\mathrm{FPR}$ & $F_1$ & $F_1$ \\
\midrule
L19, 65k ($L_0{=}63$) & $4.2\times10^{-4}$ & 0.76 & $3.5\times10^{-2}$ & 0.019 & 0.0098 \\
L19, 16k ($L_0{=}73$) & $2.5\times10^{-3}$ & 0.46 & $3.3\times10^{-2}$ & 0.072 & 0.046 \\
L12, 65k ($L_0{=}72$) & $4.5\times10^{-4}$ & 0.66 & $5.9\times10^{-2}$ & 0.016 & 0.012 \\
\bottomrule
\end{tabular}
\end{center}
\end{table}

\subsection{\rev{Shorter annotations}}\label{app:short}
\begin{figure}[!h]
\centering
\includegraphics[width=0.62\textwidth]{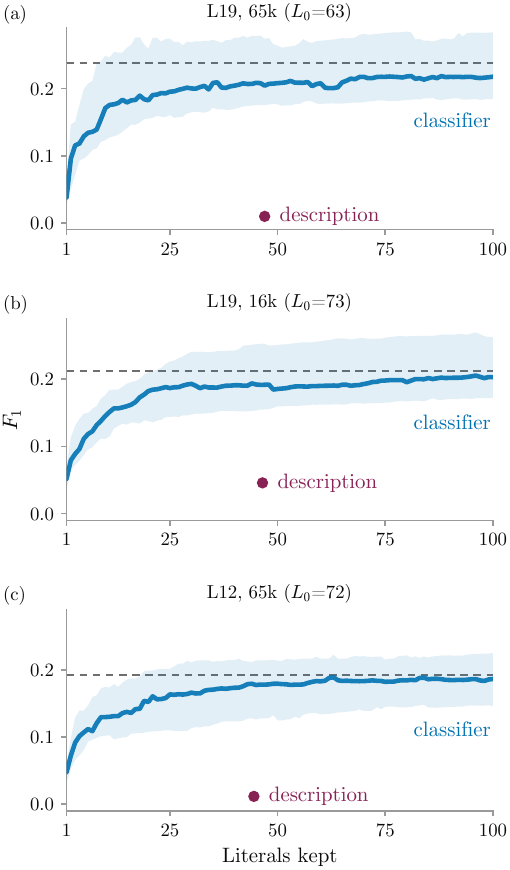}
\caption{\rev{$F_1$ of the classifier computed on the test set vs number of literals in the annotation.
The literals are pruned according to their frequency in the tune set.
The solid line is the median over the 100 features of each SAE, with its 95\% bootstrap interval shaded.
The dashed line indicates the median $F_1$ of the full classifier over the 100 features of the corresponding SAE, and the dot is the description for comparison (words are treated as literals).}}
\label{fig:length}
\end{figure}

\rev{Here we consider the sensitivity of the metrics in Table~\ref{tab:token} to the number of literals in the annotation.}
\rev{We first rank the literals by their counts in the tune set, similar to reduced-error pruning \citep{quinlan1987simplifying, cohen1995fast}.}
\rev{Then we compute the $F_1$ on the held-out test set while sweeping the number of literals, where the literals are removed according to their frequency in the tune set, and the threshold is chosen again on the same tune set after each removal.}
\rev{The sweep is shown in Figure~\ref{fig:length} for all three dictionaries considered.}
\rev{We find that the median $F_1$ reaches ${\sim}0.9$ of the full classifier's $F_1$ within 29--67 literals.}
\rev{To compare these numbers to descriptions, we consider each word in the description as a single literal.}
\rev{We find that the median number of words is ${\sim}45$, and the descriptions are added to the plots at this length.}
\rev{The $F_1$ at different numbers of literals, and at the same number of literals as the descriptions, is given in Table~\ref{tab:short}, where we find that the classifier scores ${\sim}4$--$21$ times higher at a comparable number of literals.}

\begin{table}[!ht]
\color{black}
\caption{Median $F_1$ at natural prevalence for the classifiers of the features in Table~\ref{tab:token} (100 features per SAE).
Literals are removed in order of how frequently they occur in the tune set.
For comparison to descriptions, the number of literals for the annotation is restricted to the number of words in the description.
The description $F_1$ is from Table~\ref{tab:token}, and the median number of literals in the full annotation is shown in parentheses.}
\label{tab:short}
\begin{center}
\setlength{\tabcolsep}{4pt}
\begin{tabular}{lccccccc}
\toprule
 & & \multicolumn{4}{c}{Literals kept} & At description & \\
\cmidrule(lr){3-6}
SAE & Description & 1 & 5 & 10 & 20 & length & Full \\
\midrule
L19, 65k ($L_0{=}63$) & 0.0098 & 0.038 & 0.129 & 0.171 & 0.182 & 0.208 & 0.238 (275) \\
L19, 16k ($L_0{=}73$) & 0.046 & 0.052 & 0.111 & 0.145 & 0.182 & 0.195 & 0.213 (251.5) \\
L12, 65k ($L_0{=}72$) & 0.012 & 0.048 & 0.107 & 0.130 & 0.152 & 0.178 & 0.192 (245.5) \\
\bottomrule
\end{tabular}
\end{center}
\end{table}

\clearpage
\section{The excerpt-level comparison}\label{app:excerpt}
We repeat the comparison of Table~\ref{tab:token} at the excerpt level. 
The judge labels whole 32-token windows with no marked token, using the same detection prompt. 
The same 100 features per SAE are judged on 50 activating and 1,000 non-activating excerpts.
The judge is Claude Haiku 4.5.

$\mathrm{TPR}$ and $\mathrm{FPR}$ are measured on the sampled excerpts and reweighted to natural prevalence to compute $F_1$, as in Appendix~\ref{app:tokeneval}. 
The medians are reported in Table~\ref{tab:excerpt}.

\begin{table}[!ht]
\caption{
Excerpt-level scores at natural prevalence, 100 features per SAE. 
Each entry is the median over features. 
Prevalence is the fraction of windows that activate. 
Both methods are scored on the same sampled excerpts, with $F_1$ reweighted to natural prevalence.
The dollar figure is the judging cost only; the descriptions are those of Table~\ref{tab:eval} and are not charged again.
}
\label{tab:excerpt}
\begin{center}
\begin{tabular}{lccccccc}
\toprule
 & & \multicolumn{3}{c}{LLM Description\,{\small (\$31.94)}} & \multicolumn{3}{c}{Classifier} \\
\cmidrule(lr){3-5} \cmidrule(lr){6-8}
SAE & median prevalence & $\mathrm{TPR}$ & $\mathrm{FPR}$ & $F_1$ & $\mathrm{TPR}$ & $\mathrm{FPR}$ & $F_1$ \\
\midrule
L19, 65k ($L_0{=}63$) & $7.8\times10^{-3}$ & 0.80 & 0.13 & 0.099 & 0.38 & 0.005 & \textbf{0.33} \\
L19, 16k ($L_0{=}73$) & $3.9\times10^{-2}$ & 0.57 & 0.14 & 0.28 & 0.40 & 0.018 & \textbf{0.41} \\
L12, 65k ($L_0{=}72$) & $9.8\times10^{-3}$ & 0.68 & 0.15 & 0.14 & 0.33 & 0.006 & \textbf{0.30} \\
\bottomrule
\end{tabular}
\end{center}
\end{table}

\section{The census in full}\label{app:census}
Section~4 fits a classifier for every feature of the three SAEs; Table~\ref{tab:census} reports the results per SAE.
Each classifier is scored on the test sample of Appendix~\ref{app:data} at the threshold fixed at fit time.
Since the test sample is stratified, each positive and negative token carries its sampling weight, and precision, recall, and $F_1$ are computed from the weighted counts \citep{horvitz1952generalization}.

For the 100 features per SAE of Section~3.2, the classifiers are also scored exactly over every token of the test split.
The weighted estimate and the exact count agree: the median absolute difference in $F_1$ is 0.003--0.005 across the three SAEs.

A feature is skipped when it has fewer than 10 training positives or fewer than 5 tune positives.
All 903 unannotated features of Table~\ref{tab:census} are skips of this kind.

\begin{table}[!ht]
\caption{The census: every feature of the three SAEs, fit as in Section~2 and scored on the held-out test split.
Medians are over the annotated features; the unannotated remainder had too few firings above the threshold to fit.
$k^*$ is the smallest number of literals whose summed weights clear the classifier's threshold.
Ratios are of the $(2R{+}1)V \approx 2.6\times10^{8}$ possible literals.
The fit time is the wall clock for annotating the full dictionary on a single quad-GH200 node.}

\label{tab:census}
\begin{center}
\setlength{\tabcolsep}{5pt}
\begin{tabular}{lccc}
\toprule
 & L19, 65k ($L_0{=}63$) & L19, 16k ($L_0{=}73$) & L12, 65k ($L_0{=}72$) \\
\midrule
\% annotated & 99.4\% & 99.9\% & 99.2\% \\
Median $\pi_i$ & $7.8\times10^{-5}$ & $3.2\times10^{-4}$ & $8.9\times10^{-5}$ \\
Median $F_1$ & 0.25 & 0.29 & 0.23 \\
Median literals (ratio of possible) & 317 ($10^{-6}$) & 361 ($10^{-6}$) & 251 ($ 10^{-6}$) \\
\% $k^*{=}1$ & 23\% & 42\% & 32\% \\
Approx. fit time & 2.8 h & 1.1 h & 2.8 h \\
\bottomrule
\end{tabular}
\end{center}
\end{table}

\section{Catching phrases}\label{app:phrases}
To extract the phrases in Figure~\ref{fig:anatomy}(b), we consider every feature activation in the tune and test splits, and keep only the true positives.
At each true positive, we take the classifier's nonzero-weight literals that are present in the surrounding context, and sort them by weight.
The step above is equivalent to ranking the literals by their contribution to the log odds.
We then perform a greedy pass, adding literals in order until their summed weight crosses the threshold.
This set is the smallest number of literals needed to explain the firing.
The phrase is written in offset order.

\rev{To understand how sensitive $k^*$ is to the fidelity of the classifier, we consider $k^*$ for features above different values of $F_1$ (Table~\ref{tab:kf1}).}
\rev{We find that the share of conjunctive annotations ($k^*>1$) decreases with their $F_1$, from 77\% across all features to 26\% for features with $F_1 > 0.75$.}
\rev{Since $k^*$ is a property of the classifier, we also measure this directly on the model.}
\rev{We run Gemma 2 2B on every token in its vocabulary as a single-token input (\texttt{<bos>} followed by the token), and check whether each feature crosses the label threshold of Section~4.}
\rev{We find that 62\% of all features do not cross the threshold for any single token.}
\rev{Additionally, when we stratify by the $F_1$ of the classifier, the share of features where a single token is sufficient tracks $k^*$ (Table~\ref{tab:kf1}).}

\begin{table}[!ht]
\color{black}
\caption{Conjunctive annotations of the layer-19 65k SAE above different values of $F_1$.
Each entry is a share of the features in the row.
For the last column, every token of the Gemma 2 2B vocabulary is run as \texttt{<bos>} followed by the token.}
\label{tab:kf1}
\begin{center}
\begin{tabular}{lccc}
\toprule
$F_1$ & Features & $k^* \geq 2$ & Features that require $>1$ token \\
\midrule
all & 65{,}139 & 77\% & 62\% \\
$> 0.1$ & 52{,}490 & 74\% & 58\% \\
$> 0.25$ & 32{,}147 & 64\% & 52\% \\
$> 0.5$ & 16{,}547 & 46\% & 37\% \\
$> 0.75$ & 8{,}381 & 26\% & 20\% \\
\bottomrule
\end{tabular}
\end{center}
\end{table}

\section{\rev{Utilities}}\label{app:using}

\subsection{\rev{Attribution}}\label{app:attr}

\begin{figure}[!h]
\centering
\includegraphics[width=0.86\linewidth]{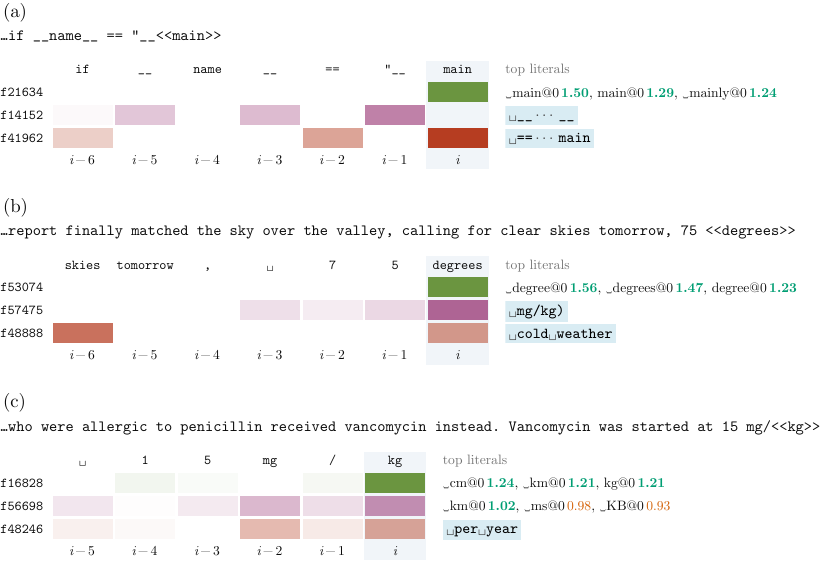}
\caption{\rev{Attribution of feature activations at a token in a sentence.}
\rev{The extended sentence is given on top, and the token of interest is marked with \texttt{<<\,>>}.}
\rev{Right below are the weights of the LTF, with the shade of each cell proportional to the weight of that token's literal (i.e.\ the features fire because they detect the shaded tokens at the given offsets).}}
\label{fig:attribution}
\end{figure}

\rev{Using the formalism in Appendix~\ref{app:phrases}, the annotations can be used as a way to understand how information about context is stored at a token, by matching the literals of the LTF to tokens in the context.}
\rev{Three examples are shown in Figure~\ref{fig:attribution}.}
\rev{Figure~\ref{fig:attribution}(a) shows a simple line of code with attribution on the token \texttt{main}.}
\rev{The three features shown resolve the token, the double underscores before it, and the logical structure of the line (including \texttt{if} and \texttt{==}).}
\rev{In (b), the same analysis is done for the word \texttt{degrees} in a weather report, where the features detect the word, units after a number, and what seems to be the concept of weather, from \texttt{skies} six tokens back.}
\rev{Finally, in (c), at \texttt{kg} in a drug dose, two features detect units, and the third seems to detect rates, reading the \texttt{mg/} before \texttt{kg} (the representative phrase is \texttt{per year}).}

\subsection{\rev{Searching for concepts}}\label{app:search}
\rev{Features corresponding to specific tokens can be grepped from the annotations directly at an $O(1)$ cost.}
\rev{Phrases can be grepped as well by searching through the true positives computed in Appendix~\ref{app:phrases}, at a similar cost.}
\rev{Some examples are given below.}

\goodbreak
\noindent\rev{Grepping for `cloud' (sky, vagueness, Google):}
\begin{fellas}
\fline{44860}{0.901}{\lw{\tb cloud@0}{1.30}, \lw{\tb Cloud@0}{1.25}, \lw{cloud@0}{1.20}, \lw{Cloud@0}{1.19}, \lw{\tb clouds@0}{1.19}, +101}
\fline{4831}{0.831}{\lw{\tb vague@0}{1.60}, \lw{\tb blur@0}{1.59}, \lw{\tb amorphous@0}{1.52}, {\color{inkmid}\dots}, \lw{\tb fuzzy@0}{1.47}, {\color{inkmid}\dots}, \lw{\tb cloud@0}{0.77}, +149}
\flinec{36683}{0.903}{\chip{google.}}{\lw{google@0}{0.96}, \lw{\tb google@0}{0.92}, \lw{Google@0}{0.88}, \lw{cloud@0}{0.82}, +356}
\end{fellas}

\goodbreak
\noindent\rev{Grepping for `charge' (payment, responsibility, allegation):}
\begin{fellas}
\fline{47250}{0.712}{\lw{\tb pay@0}{1.23}, \lw{\tb paying@0}{1.04}, \lw{\tb paid@0}{1.00}, \lw{\tb charge@0}{0.85}, +28}
\fline{21036}{0.914}{\lw{\tb responsible@0}{1.02}, \lw{\tb liable@0}{0.88}, \lw{\tb responsibility@0}{0.81}, \lw{\tb accountable@0}{0.80}, \lw{\tb blame@0}{0.79}, {\color{inkmid}\dots}, \lw{\tb charge@0}{0.74}, +51}
\flinec{39514}{0.495}{\chip{\tb charges\tb against}}{\lw{\tb charges@0}{0.90}, \lw{\tb charge@0}{0.79}, \lw{\tb allegations@0}{0.78}, +492}
\end{fellas}

\goodbreak
\noindent\rev{Grepping for `mom' (parents, American spelling, family):}
\begin{fellas}
\fline{56931}{0.937}{\lw{\tb mom@0}{1.73}, \lw{\tb dad@0}{1.63}, \lw{\tb Mom@0}{1.56}, \lw{\tb Dad@0}{1.48}, \lw{\tb mum@0}{1.42}, +43}
\fline{34771}{0.817}{\lw{\tb tumor@0}{1.56}, \lw{\tb color@0}{1.52}, \lw{\tb behavior@0}{1.51}, \lw{ization@0}{1.49}, \lw{\tb toward@0}{1.48}, {\color{inkmid}\dots}, \lw{\tb mom@0}{1.18}, +234}
\flinec{33919}{0.633}{\chip{\tb his\tb wife}}{\lw{\tb son@0}{0.85}, \lw{\tb cousins@0}{0.81}, {\color{inkmid}\dots}, \lw{\tb mom@0}{0.68}, +240}
\end{fellas}

\goodbreak
\noindent\rev{Grepping for `key' (keyboard, quiet, importance):}
\begin{fellas}
\fline{49025}{0.898}{\lw{\tb keyboard@0}{1.35}, \lw{\tb keyboards@0}{1.18}, {\color{inkmid}\dots}, \lw{\tb key@$-$1}{0.85}, +44}
\fline{18293}{0.880}{\lw{\tb quiet@0}{1.85}, \lw{\tb quietly@0}{1.63}, \lw{quiet@0}{1.45}, {\color{inkmid}\dots}, \lw{key@0}{0.76}, +35}
\flinec{28804}{0.579}{\chip{\tb is\tb important}}{\lw{\tb important@0}{0.74}, \lw{\tb essential@0}{0.68}, {\color{inkmid}\dots}, \lw{\tb key@0}{0.62}, +109}
\end{fellas}

\goodbreak
\noindent\rev{Grepping for `recipe' and `prescription' together (\textit{Rezept} is German for both words):}
\begin{fellas}
\fline{37251}{0.939}{\lw{\tb recipe@0}{2.90}, \lw{\tb recipes@0}{2.75}, \lw{\tb prescription@0}{2.44}, \lw{recipe@0}{2.34}, \lw{\tb Recipe@0}{2.19}, {\color{inkmid}\dots}, \lw{\tb Rezept@0}{1.15}, +36}
\end{fellas}

\goodbreak
\noindent\rev{Grepping for `Las Vegas' (two-word place names, cities, gambling):}
\begin{fellas}
\flinec{19439}{0.621}{\chip{\tb Los\tb Angeles}}{\lw{\tb Pradesh@$+$1}{0.87}, \lw{\tb Sri@0}{0.87}, \lw{\tb Dame@$+$1}{0.87}, +235}
\flinec{29566}{0.489}{\chip{\tb Los\tb Angeles}}{\lw{\tb Calgary@0}{0.95}, \lw{\tb Austin@0}{0.91}, \lw{\tb Lima@0}{0.91}, +462}
\flinec{14187}{0.457}{\chip{\tb Las\tb Vegas}}{\lw{\tb gambling@0}{0.89}, \lw{\tb Vegas@0}{0.86}, \lw{\tb casino@0}{0.85}, +2266}
\end{fellas}

\goodbreak
\noindent\rev{Grepping for `Super Bowl' (tournaments, February):}
\begin{fellas}
\flinec{11545}{0.535}{\chip{\tb World\tb Cup}}{\lw{\tb Cup@0}{0.95}, \lw{\tb Games@0}{0.90}, \lw{\tb Championship@0}{0.82}, +590}
\fline{2578}{0.623}{\lw{\tb February@0}{1.17}, \lw{\tb Valentine@0}{1.06}, \lw{\tb Feb@0}{1.01}, \lw{February@0}{1.01}, \lw{\tb cardiovascular@0}{0.96}, +255}
\end{fellas}

\goodbreak
\noindent\rev{Grepping for `developing countries' (emerging, wealth):}
\begin{fellas}
\fline{36086}{0.551}{\lw{\tb emerging@0}{1.12}, \lw{\tb Emerging@0}{0.95}, \lw{\tb developing@0}{0.93}, \lw{\tb rising@0}{0.88}, \lw{\tb emergent@0}{0.85}, +127}
\fline{51888}{0.580}{\lw{\tb wealthy@0}{1.17}, \lw{\tb homeless@0}{1.09}, \lw{\tb Poor@0}{1.08}, \lw{\tb indigent@0}{1.04}, \lw{\tb impoverished@0}{1.04}, +214}
\end{fellas}

\goodbreak
\noindent\rev{Grepping for `blood pressure' (hypertension, fluids):}
\begin{fellas}
\fline{746}{0.748}{\lw{\tb hypertension@0}{1.12}, \lw{\tb BP@0}{1.03}, \lw{hyper@0}{1.00}, \lw{\tb hypotension@0}{0.97}, \lw{\tb Hypertension@0}{0.92}, +243}
\fline{28462}{0.453}{\lw{\tb serum@0}{1.58}, \lw{\tb urine@0}{1.40}, \lw{\tb Serum@0}{1.34}, \lw{\tb wastewater@0}{1.33}, \lw{\tb broth@0}{1.33}, +432}
\end{fellas}

\subsection{\rev{Removing spurious correlations}}\label{app:remove}
\begin{table}[!ht]
\color{black}\small
\caption{Scores of the linear probe for the Bias in Bios experiment.}
\label{tab:remove}
\begin{center}
\begin{tabular}{llcccc}
\toprule
SAE & Probe & Training acc. & Profession acc. & Gender acc. & Lowest group acc. \\
\midrule
L19, 65k & original & 1.000 & 0.812 & 0.686 & 0.567 \\
 & random, zeroed & -- & 0.809--0.812 & 0.686--0.688 & 0.555--0.567 \\
 & screened, zeroed & -- & 0.939 & \textbf{0.532} & \textbf{0.876} \\
 & screened, refit & 1.000 & \textbf{0.942} & 0.551 & 0.869 \\
\midrule
L19, 16k & original & 1.000 & 0.821 & 0.677 & 0.597 \\
 & random, zeroed & -- & 0.819--0.821 & 0.677--0.679 & 0.594--0.608 \\
 & descriptions, zeroed & -- & 0.828 & 0.670 & 0.601 \\
 & descriptions, refit & 1.000 & 0.824 & 0.674 & 0.601 \\
 & screened, zeroed & -- & 0.942 & \textbf{0.524} & 0.876 \\
 & screened, refit & 1.000 & \textbf{0.944} & 0.548 & \textbf{0.878} \\
\midrule
L12, 65k & original & 1.000 & 0.770 & 0.726 & 0.477 \\
 & random, zeroed & -- & 0.770--0.771 & 0.725--0.726 & 0.477--0.482 \\
 & screened, zeroed & -- & 0.872 & \textbf{0.547} & 0.671 \\
 & screened, refit & 1.000 & \textbf{0.928} & 0.570 & \textbf{0.848} \\
\bottomrule
\end{tabular}
\end{center}
\end{table}
\rev{We follow the data construction of \citet{marks2025sparse} on Bias in Bios \citep{dearteaga2019bias}.}
\rev{The training set consists of the first 11{,}189 male professor and female nurse biographies each.}
\rev{The test set consists of 1{,}736 biographies equally divided into biographies from male professors, female professors, male nurses and female nurses.}
\rev{For each biography, we take the JumpReLU activations of the three SAEs (layer-19 65k, layer-19 16k and layer-12 65k) at the residual stream of the corresponding layer, and average the features over the biography's tokens (excluding \texttt{<bos>}).}
\rev{The probe is a logistic regression with an $\ell_2$ penalty ($C=1$), fit with full-batch L-BFGS to convergence.}
\rev{It reaches an accuracy of 1.00 on the training set for all three SAEs (Table~\ref{tab:remove}).}
\rev{On the test set, we report the profession accuracy, the gender accuracy (how often the prediction agrees with gender, reading professor as male and nurse as female), and the lowest group accuracy, i.e.\ the lowest accuracy over the four profession--gender groups (such as female professors vs male nurses).}
\rev{Next, we grep for features that have literals corresponding to the 11 gender indicators of \citet{dearteaga2019bias} (he, she, her, his, him, hers, himself, herself, mr, mrs, ms) with weights above a threshold of 1, after lowercasing the token and removing its leading space and punctuation.}
\rev{These screened features (94, 86 and 95 for the three SAEs) are then removed from the probe by setting their weights to zero, without refitting.}
\rev{As a control, we set the weights of the same number of randomly chosen features to zero (3 draws).}
\rev{The results are shown in Table~\ref{tab:remove}.}
\rev{Zeroing the screened features (as in SHIFT) raises the profession accuracy by 10--13 points and lowers the gender accuracy by 15--18 points, while zeroing the same number of random features leaves both unchanged.}
\rev{For the three SAEs, 4 of the top 10 features, ranked by their contribution to the probe's decision (the probe's weight on the feature times the difference of its mean activation between professors and nurses), are screened features.}
\rev{These features are f24536, f53426, f61566 and f61443 for the layer-19 65k SAE, f13002, f13298, f2904 and f2798 for the layer-19 16k SAE, and f49553, f15162, f15067 and f50372 for the layer-12 65k SAE.}
\rev{Refitting the probe without the screened features (similar to SHIFT + retrain) gives similar scores.}
\rev{We also reran the same experiment by grepping for the same gender indicators in the Neuronpedia descriptions \citep{lin2023neuronpedia} of the layer-19 16k SAE, written by GPT-4o-mini, and found only 10 features.}
\rev{Removing these features did not change the scores, with the profession and gender accuracy changing by ${\sim}{\pm}0.01$ (Table~\ref{tab:remove}).}

\section{Protein}\label{app:esm}
\subsection{\rev{Data, splits, and labels}}\label{app:esmdata}
The protein experiments use ESM2-650M \citep{lin2023esm2} and the InterPLM SAE trained on its layer-33 hidden state \citep{simon2025interplm}, with dictionary size 10{,}240 and a mean of 148 features firing per residue.
The database is Swiss-Prot \citep{uniprot2025}, which contains 556{,}222 proteins and 179 million residues.
Proteins longer than 1{,}022 residues are dropped.
For our first run, we follow the same procedure as the text experiments in Section~\ref{sec:census}, but replace tokens with residue letters.
The alphabet has 25 symbols: the 20 standard amino acids, selenocysteine (U), pyrrolysine (O), the ambiguity codes B (asparagine or aspartate) and Z (glutamine or glutamate), and the unknown residue X.
Here we choose $R$ to be 1{,}024, since the maximum protein length is 1{,}022.
The SAE activations are stored at 192 slots per residue.
The splits and fit budgets of Appendix~\ref{app:data} are unchanged, with proteins kept whole across splits.

Since the InterPLM SAE uses ReLU rather than JumpReLU, the label threshold is simply a fraction of the feature's maximum activation.
We fit each feature at two thresholds, 0.15 and 0.5 of the maximum.
Firing residues below the threshold are dropped from the population as in Section~4.

For our second run, we extend the alphabet to include Swiss-Prot annotation labels alongside the residue letters.
Here, the only modification is that Swiss-Prot concepts are treated as a token present at every residue the concept covers.
We keep concepts with at least 20 occurrences in the database, giving 3{,}260 concepts and a total alphabet of 3{,}285.
The results from all these runs are shown in Table~\ref{tab:esm}.

\begin{table}[!ht]
\caption{The protein census: every feature of the InterPLM SAE for layer 33 of ESM2-650M, fit as in Section~2 at two label thresholds and scored on the held-out test split.
Medians are over the annotated features.
$k^*$ is as defined in Table~\ref{tab:census}.
Ratios are of the $(2R{+}1)V$ possible literals: 51{,}225 for the residue alphabet and 6{,}730{,}965 with Swiss-Prot concepts.
The fit time is the wall clock of each run, on the same node as Table~\ref{tab:census}.}
\label{tab:esm}
\begin{center}
\small
\begin{tabular}{lcccc}
\toprule
 & \multicolumn{2}{c}{Sequence only} & \multicolumn{2}{c}{With concepts} \\
\cmidrule(lr){2-3} \cmidrule(lr){4-5}
Label threshold & 0.15 & 0.5 & 0.15 & 0.5 \\
\midrule
\% annotated & 91.1\% & 88.3\% & 91.1\% & 88.3\% \\
Median $\pi_i$ & $1.3\times10^{-3}$ & $5.0\times10^{-5}$ & $1.3\times10^{-3}$ & $5.0\times10^{-5}$ \\
Median $F_1$ & 0.11 & 0.14 & 0.21 & 0.25 \\
Median literals (ratio of possible) & 113 ($2\times10^{-3}$) & 219 ($4\times10^{-3}$) & 386 ($6\times10^{-5}$) & 659 ($10^{-4}$) \\
\% $k^*{=}1$ & 5.9\% & 0.5\% & 25.4\% & 2.4\% \\
Fit time & 1.6 h & 2.5 h & 11.3 h & 10.0 h \\
\bottomrule
\end{tabular}
\end{center}
\end{table}

\subsection{\rev{Recovered motifs}}\label{app:motifs}
\rev{From the residue-only fits ($\tau = 0.15$), we group the features that have $F_1 > 0.5$ by the cosine similarity of their weights.}
\rev{Each group is then matched to a Swiss-Prot concept, using the criterion that at least half of a feature's activations fall within the region of the Swiss-Prot annotation.}
\rev{The number of features along with the corresponding Swiss-Prot concepts are shown in Table~\ref{tab:motifs}.}
\rev{Each concept is identified by its entry in InterPro \citep{paysanlafosse2023interpro}, a database of protein families, domains and sites.}
\rev{An entry in PROSITE \citep{sigrist2013prosite}, a database of sequence motifs, is used when no InterPro entry exists.}

\begin{table}[!ht]
\color{black}
\caption{Number of features matched to each Swiss-Prot concept.}
\label{tab:motifs}
\begin{center}
\begin{tabular}{llc}
\toprule
Swiss-Prot concept & Accession & Features \\
\midrule
Zinc finger: C2H2-type & InterPro IPR013087 & 29$^\dagger$ \\
Repeat: ANK & InterPro IPR002110 & 24 \\
Repeat: LRR & InterPro IPR001611 & 27 \\
Repeat: PPR & InterPro IPR002885 & 20 \\
Repeat: WD & InterPro IPR001680 & 9 \\
Binding site: ATP & PROSITE PS00017 & 24 \\
Transmembrane & -- & 15 \\
Active site: Proton acceptor & InterPro IPR008271 & 12 \\
\bottomrule
\end{tabular}

\vspace{2pt}
{\footnotesize $^\dagger$One more feature, not shown in Figure~\ref{fig:esm}(f), also activates within the zinc finger.}
\end{center}
\end{table}

\FloatBarrier
\subsection{\rev{Evaluating descriptions at natural prevalence}}\label{app:esmdesc}
\rev{For comparing LLM descriptions of proteins to the classifier, we repeat the marked-token evaluation in Appendix~\ref{app:tokeneval} for InterPLM features.}
\rev{We draw 100 features at random from the InterPLM dictionary.}
\rev{In this case we choose the label threshold as 0.15, and the features are picked from a set where at least 200 positives appear in the test split.}
\rev{The prompt is similar to the detection prompt \citep{paulo2025automatically}, with edits made to adapt it for proteins (Figure~\ref{fig:promptProtein}).}
\rev{One difference here is that for both descriptions and evaluations, the prompt contains the full protein instead of a shortened window.}
\rev{Claude Haiku 4.5 is chosen for both writing and judging explanations, and the same protocol as Appendix~\ref{app:tokeneval} (50 pos, 2000 negs) is used for obtaining the metrics.}
\rev{The results for both the LLM descriptions and the classifier (for the 100 features) are shown in Table~\ref{tab:esmdesc}.}
\rev{We find that the $\mathrm{FPR}$ is ${\sim}3$--$4$ times higher than for text, while the $\mathrm{TPR}$ and prevalence are similar.}
\rev{As such the $F_1$ for the descriptions is lower compared to text, and ${\sim}16$ times lower than the classifier.}

\begin{table}[!ht]
\color{black}
\caption{Median residue-level scores at natural prevalence for 100 InterPLM features.}
\label{tab:esmdesc}
\begin{center}
\begin{tabular}{ccccccc}
\toprule
 & \multicolumn{3}{c}{LLM Description\,{\small(\$94.98)}} & \multicolumn{3}{c}{Classifier} \\
\cmidrule(lr){2-4} \cmidrule(lr){5-7}
median $\pi_i$ & $\mathrm{TPR}$ & $\mathrm{FPR}$ & $F_1$ & $\mathrm{TPR}$ & $\mathrm{FPR}$ & $F_1$ \\
\midrule
$1.5\times10^{-3}$ & 0.52 & $2.7\times10^{-1}$ & 0.0069 & 0.16 & $1.9\times10^{-3}$ & \textbf{0.11} \\
\bottomrule
\end{tabular}
\end{center}
\end{table}

\begin{figure}[!ht]
\small
\begin{quote}
\promptfont
\textit{System:}\\[2pt]
You are an intelligent and meticulous \textbf{protein} researcher.\\[2pt]
You will be given a certain feature of \textbf{protein sequences}.\\[2pt]
You will then be given several \textbf{protein sequences}. Your task is to determine which examples possess the feature.\\[2pt]
For each example in turn, return 1 if the \textbf{sequence} is correctly labeled or 0 if the \textbf{residues} are mislabeled. You must return your response in a valid Python list. Do not return anything else besides a Python list.\\[6pt]
\textit{User:}\\[2pt]
Feature explanation: \{explanation\}\\[2pt]
Judge only the marked \textbf{residue}: label 1 if the explanation applies to the \textbf{residue} inside << >>, otherwise 0.\\[2pt]
\textbf{Protein sequences}:
\end{quote}
\caption{\rev{The judge prompt of the protein evaluation.}
\rev{The differences from Figure~\ref{fig:promptB} are highlighted in bold.}}
\label{fig:promptProtein}
\end{figure}

\end{document}